\documentclass[11pt]{article}
\usepackage[T1]{fontenc}
\usepackage{lmodern,amsmath,amssymb,amsthm,mathtools,microtype}
\usepackage[margin=1in]{geometry}
\usepackage{enumitem,booktabs,array}
\usepackage[Symbolsmallscale]{upgreek}
\usepackage{xcolor}
\usepackage{needspace}
\usepackage{algpseudocode}
\algrenewcommand\algorithmicrequire{\textbf{Input:}}
\algrenewcommand\algorithmicensure{\textbf{Output:}}
\usepackage{tikz}
\usetikzlibrary{patterns}
\usetikzlibrary{arrows.meta,shapes.geometric}
\usetikzlibrary{positioning,decorations.pathreplacing,calc}
\usepackage[nottoc,notlof,notlot]{tocbibind}
\usepackage[colorlinks=true,linkcolor=blue,citecolor=blue,urlcolor=blue]{hyperref}
\newtheorem{theorem}{Theorem}[section]
\newtheorem{lemma}[theorem]{Lemma}
\newtheorem{proposition}[theorem]{Proposition}

\theoremstyle{definition}

\newtheorem{definition}[theorem]{Definition}
\newtheorem{construction}[theorem]{Construction}
\newtheoremstyle{sampler}{8pt}{8pt}{\normalfont}{}{\bfseries}{.}{ }{}
\theoremstyle{sampler}
\newtheorem{algorithmthm}[theorem]{Algorithm}

\theoremstyle{remark}
\newtheorem{remark}[theorem]{Remark}
\newcommand{\R}{\mathbb R}
\newcommand{\E}{\mathbb E}
\newcommand{\PP}{\mathbb P}
\newcommand{\umin}{u_{\min}}
\newcommand{\umax}{u_{\max}}

\newcommand{\laweq}{\stackrel{\rm law}{=}}

\newcommand{\normal}{\mathsf N}
\DeclareMathOperator{\law}{Law}
\newcommand{\TV}{\mathsf{TV}}
\newcommand{\KL}{\mathsf{KL}}

\DeclareMathOperator{\tr}{tr}
\DeclareMathOperator{\supp}{supp}

\newcommand{\dd}{\mathrm d}
\newcommand{\deq}{\coloneqq}
\DeclarePairedDelimiter{\norm}{\lVert}{\rVert}
\DeclarePairedDelimiter{\abs}{\lvert}{\rvert}
\newcommand{\esc}{\varepsilon_{\rm sc}}

\newcommand{\HH}{\mathsf H}
\newcommand{\dstar}{\mathsf{d}_\star}

\newcommand{\shat}{\widehat{\mathsf{s}}}

\allowdisplaybreaks
\numberwithin{equation}{section}
\renewcommand{\le}{\leqslant}
\renewcommand{\leq}{\leqslant}
\renewcommand{\ge}{\geqslant}

\providecommand{\umin}{u_{\min}}
\providecommand{\umax}{u_{\max}}

\newcommand{\Cclip}{C_{\rm clip}}

\newcommand{\asel}{a_{\rm sel}}

\newcommand{\Kcap}{K_{\rm cap}}

\newcommand{\eps}{\epsilon}
\renewcommand{\esc}{\epsilon_{\rm sc}}

\renewcommand{\hat}[1]{\widehat{#1}}

\usetikzlibrary{positioning,decorations.pathreplacing,calc}

\usepackage[most]{tcolorbox}
\newenvironment{boxedalg}[1]
  {\par\addvspace{6pt}\begin{tcolorbox}[enhanced jigsaw,breakable,colback=white,colframe=black,
                     boxrule=0.5pt,sharp corners,left=6pt,right=6pt,top=5pt,bottom=5pt]\refstepcounter{theorem}\noindent\textbf{Algorithm~\thetheorem} (#1).\par\smallskip}
  {\end{tcolorbox}\par\addvspace{6pt}}

\makeatletter
\renewcommand{\paragraph}{\@startsection{paragraph}{4}{\z@}{1.25ex \@plus 1ex \@minus .2ex}{-1em}{\normalfont\normalsize\bfseries}}
\makeatother

\usepackage{times}

\usepackage{mathtools}
\mathtoolsset{showonlyrefs}

\hypersetup{hypertexnames=false}

\DeclareMicrotypeSet*[expansion]{textwithlowerfigures}
  {encoding={OT1,T1,T2A,LY1,OT4,QX,T5,TS1,EU1,EU2,TU},family={rm*,sf*},
   font={T1/lmr/m/n/9,T1/lmr/bx/n/9,T1/lmr/m/n/10,T1/lmr/bx/n/10,OT1/lmr/m/n/10}}
\definecolor{FigBlue}{HTML}{0077C8}
\definecolor{FigTeal}{HTML}{009B91}
\definecolor{FigOrange}{HTML}{E56B1F}
\definecolor{FigPurple}{HTML}{7C4DCC}
\definecolor{FigGreen}{HTML}{2E9D54}
\definecolor{FigGold}{HTML}{E8AB16}
\definecolor{FigInk}{HTML}{20344A}
\definecolor{FigBrown}{HTML}{8A6B52}
\definecolor{FigAllMix}{HTML}{77705F}

\title{Settling the query complexity of diffusion model sampling}
\author{\begin{tabular}{@{}*{3}{w{c}{9em}@{}}}
  Fan Chen\rlap{\thanks{Department of Electrical Engineering and Computer Science, Massachusetts Institute of Technology.
    Email: \href{mailto:fanchen@mit.edu}{fanchen@mit.edu}.}} &
  Sitan Chen\rlap{\thanks{SEAS, Harvard University.
    Email: \href{mailto:sitan@seas.harvard.edu}{sitan@seas.harvard.edu}. Supported in part by NSF CAREER award CCF-2441635.}} &
  Sinho Chewi\rlap{\thanks{Department of Statistics and Data Science, Yale University.
    Email: \href{mailto:sinho.chewi@yale.edu}{sinho.chewi@yale.edu}.}} \\[0.25em]
  Jianfeng Lu\rlap{\thanks{Department of Mathematics, Duke University.
    Email: \href{mailto:jianfeng@math.duke.edu}{jianfeng@math.duke.edu}.}} &
  Liye Wang\rlap{\thanks{Tsinghua University.
    Email: \href{mailto:ly-wang23@mails.tsinghua.edu.cn}{ly-wang23@mails.tsinghua.edu.cn}.}} &
  Matthew S. Zhang\rlap{\thanks{Department of Mathematics, Massachusetts Institute of Technology.
    Email: \href{mailto:shuns436@mit.edu}{shuns436@mit.edu}.}}
  \end{tabular}}
\date{December 18, 2026}

\input{appendix_labels}
\usepackage{silence}
\begin{document}
\maketitle

\thispagestyle{empty}

\begin{abstract}
A long line of work has established that diffusion models can efficiently sample from arbitrary distributions $\pi$ with bounded second moment, given approximate access to the scores $\nabla \ln \pi_t$ along a diffusion. Prior works showed that it suffices for the number of score queries to scale \emph{linearly} in the dimension $d$ of the distribution~\cite{benton2024nearly,conforti2025kl}. A recent lower bound of~\cite{xun2026query} showed there exist distributions for which at least $\widetilde \Omega(\sqrt{d})$ queries are necessary, leaving a quadratic gap.

In this work, we present a diffusion sampler that uses $\widetilde{O}(\sqrt{d})$ queries, closing this gap. This is the first result to achieve provable acceleration over the linear rate for arbitrary distributions.

More generally, our algorithm achieves an optimal trade-off between query complexity and robustness to score error. Specifically, given $\epsilon_{\rm sc}$-accurate scores and a trade-off parameter $\eta\in[1/\sqrt{d},1]$, our algorithm uses $\widetilde{O}(\eta d)$ queries to produce a sample with statistical error $\widetilde{O}(\epsilon_{\rm sc}/\sqrt{\eta})$, and we also prove that this trade-off is tight.

\vspace{0.5in}
{\scriptsize \em \noindent \textbf{AI usage.}
Our main result was obtained with the use of AI tools. The initial version of the result was proved by a model on September 15, 2026.
Since then, with further interaction with the model, we have simplified the proof significantly and expended substantial effort to digest the proof.
However, the full argument remains quite technically intricate, and we felt that a dense technical manuscript would only obscure the ideas without any particular benefit to the community.
Instead, we have opted to formalize the proofs in Lean\footnote{We have not thoroughly checked the Lean files, so we put forth the Lean repository as further evidence, rather than a certificate, of correctness.}, and have released accompanying \href{https://github.com/optimal-diffusions}{GitHub repositories} containing both the Lean verification and a manuscript with the detailed proofs prepared with heavy AI assistance.
In this document, we have prepared a human-facing exposition of the key ideas and context, which we hope will be more palatable.
No AI tools were used in the preparation of this document, except for proofreading and for figures.
}
\end{abstract} 

\newpage

\thispagestyle{empty}

\tableofcontents{}

\newpage

\setcounter{page}{1}

\section{Introduction}

Diffusion- and flow-based models~\cite{Soh+15NonEquib, SonErm19Gradients, HoJaiAbb20DDPM, Song+21SDE, song2021denoising, lipman2023flow, liu2023flow, albergo2025stochastic} have attracted considerable attention due to their state-of-the-art performance for generative modeling across many domains.
At their heart, these methods revolve around a simple recipe. Given a data distribution $\pi$ over $\mathbb{R}^d$, let $\pi_r\triangleq \pi * \mathsf{N}(0, rI)$ denote the smoothed distribution, and let $\mathsf s_r \triangleq \nabla \log \pi_r$ denote the corresponding \emph{score function}. First, given samples from $\pi$, train a neural network with denoising score matching to learn \emph{score estimates} $\{\shat_t\}_{t>0}$ of $\{\mathsf{s}_t\}_{t > 0}$~\cite{Hyv05ScoreMatch, Vin11ScoreMatch, SonErm19Gradients, Song+21MLDiffusion}. Then at inference time, starting from pure noise, make queries to the score estimates to progressively denoise until one produces a sample.
A standard performance metric in the literature is to minimize the number of function evaluations, or NFEs, needed to generate a single sample. In our language, NFEs correspond to the number of queries to $\{\shat_t\}_{t>0}$. 

\paragraph{Provable guarantees for diffusion model sampling.} The works~\cite{chen2023sampling,LeeLuTan23SGMGeneral} first proved that one can sample from essentially arbitrary data distributions given a polynomial number of queries, provided that the score estimates $\{\shat_t\}_{t>0}$ are accurate. Following these works, this theoretical setting has been the subject of intense study, with many subsequent works providing improved bounds, often under stronger assumptions. Under the same set of minimal assumptions (see Section~\ref{sec:related}), there have only been two main improvements. First, the works~\cite{benton2024nearly,conforti2025kl} showed that $\widetilde{O}(d/\epsilon^2)$ queries suffice to achieve $\epsilon^2$ error in $\KL$. Second, \cite{li2025odt} improved the rate to $\widetilde{O}(d/\epsilon)$ for $\epsilon$ error in $\TV$, and~\cite{Chen+26HighAccDiffusion} improved this dependence on $1/\epsilon$ to \emph{polylogarithmic} via first-order rejection sampling (FORS).

Yet to date, it was unknown whether linear dependence in the dimension $d$ was necessary for general distributions. \cite{xun2026query} showed a lower bound of $\widetilde\Omega(\sqrt{d})$, leaving open a quadratic gap. Given the status quo for other generative modeling paradigms, there was reason to believe linear in $d$ was closer to the truth: to generate a $d$-dimensional output, an autoregressive language model trivially requires $d$ forward passes, and recently it was shown that masked diffusion models~\cite{chen2026optimal} also require $\Omega(d)$ queries to approximately sample from general distributions.

\subsection{Our results} 

In this work, we finally close this gap, up to logarithmic factors. Surprisingly, we show that $\widetilde{O}(\sqrt{d})$ queries suffice provided that the score estimates are sufficiently accurate.
Beyond its mathematical value, this result is also of interest as it introduces novel algorithmic ingredients---namely, adaptive time steps and a new variant of rejection sampling over path space---which could find uses in other contexts.

We begin by formally stating the main result. Assume that $\mathbb E\|X_0\|^2\le d$ for $X_0\sim\pi$. Fix a smoothing parameter $\delta\in(0,1)$, an accuracy parameter $\epsilon\in(0,1)$, and a \emph{trade-off} parameter $\eta\in(0,1]$. Following~\cite{chen2023sampling,LeeLuTan23SGMGeneral}, our goal is to sample from the (slightly noised) target distribution $\pi_\delta \triangleq \pi * \mathsf{N}(0,\delta I)$.
This corresponds to \emph{early stopping} along the reverse diffusion, and our complexity guarantees will only scale logarithmically in $1/\delta$.

Throughout, we write
\begin{equation}
    \ell \triangleq C^* \log \frac{2d}{\eta \delta\epsilon} \qquad \text{and} \qquad D \triangleq \dstar + \ell\,,
\end{equation}
where $C^*$ is a sufficiently large absolute constant, and $\dstar\leq d$ is the \emph{intrinsic dimension} of $\pi$, defined in \eqref{eq:intrinsic-dimension}. The sampler takes $\dstar$ as input. Any supplied upper bound in $[\dstar,d]$ can replace it throughout the upper-bound analysis.
Also, we define the score error
\begin{align*}
    \epsilon_{\rm sc}^2 \triangleq \sup_{t \ge \delta} t\,\E_{\pi_t}\|\shat_t - \mathsf s_t\|^2\,.
\end{align*}

Our main result achieves the following trade-off between \emph{query complexity} and \emph{score error blowup}, controlled by the parameter $\eta$.

\begin{theorem}\label{thm:main}
    For any $\eta\in (0,1]$, there is a sampling algorithm that uses at most $(\sqrt{\dstar}+\eta\,\dstar)\cdot \ell^{6}$ score queries and has output law $\hat{\pi}$ satisfying
    \begin{equation}
        \TV(\hat{\pi}, \pi_\delta) \le \HH(\hat{\pi}, \pi_\delta) \leq \epsilon + \frac{\epsilon_{\rm sc}}{\sqrt{\eta}} \cdot \ell^{3}\,.
    \end{equation}
\end{theorem}

\begin{figure}[htbp]
\centering
\begin{tikzpicture}
  %% drawn for d_star = 64, x stretched by 1.3; the strips left of amplification 1, below sqrt(d_star), and above d_star are not to scale
  % achievable: previous work (above d_star) and Theorem~\ref{thm:main} (between the curve and d_star)
  \fill[gray!22] (1.100,4.805) rectangle (10.395,5.805);
  \fill[blue!12] (1.100,4.805) -- (1.182,4.613) -- (1.264,4.433) -- (1.346,4.265) -- (1.426,4.107) -- (1.508,3.959) -- (1.590,3.819) -- (1.672,3.688) -- (1.754,3.565) -- (1.836,3.448) -- (1.918,3.338) -- (1.998,3.233) -- (2.080,3.135) -- (2.162,3.041) -- (2.244,2.952) -- (2.326,2.868) -- (2.408,2.788) -- (2.488,2.712) -- (2.570,2.640) -- (2.652,2.571) -- (2.734,2.505) -- (2.816,2.442) -- (2.898,2.382) -- (2.980,2.325) -- (3.060,2.270) -- (3.142,2.218) -- (3.224,2.168) -- (3.306,2.120) -- (3.388,2.074) -- (3.470,2.029) -- (3.552,1.987) -- (3.632,1.946) -- (3.714,1.907) -- (3.796,1.870) -- (3.878,1.834) -- (3.960,1.799) -- (4.042,1.766) -- (4.124,1.733) -- (4.204,1.702) -- (4.286,1.672) -- (4.368,1.644) -- (4.450,1.616) -- (4.532,1.589) -- (4.614,1.563) -- (4.694,1.538) -- (4.776,1.514) -- (4.858,1.490) -- (4.940,1.468) -- (5.022,1.446) -- (5.104,1.424) -- (5.186,1.404) -- (5.267,1.384) -- (5.348,1.365) -- (5.430,1.346) -- (5.512,1.328) -- (5.594,1.310) -- (5.676,1.293) -- (5.758,1.277) -- (5.839,1.261) -- (5.920,1.245) -- (6.002,1.230) -- (6.084,1.216) -- (6.166,1.201) -- (6.248,1.187) -- (6.330,1.174) -- (6.411,1.161) -- (6.492,1.148) -- (6.574,1.136) -- (6.656,1.123) -- (6.738,1.112) -- (6.820,1.100) -- (6.902,1.089) -- (6.982,1.078) -- (7.064,1.068) -- (7.146,1.057) -- (7.228,1.047) -- (7.310,1.037) -- (7.392,1.028) -- (7.473,1.018) -- (7.555,1.009) -- (7.636,1.000) -- (10.395,1.000) -- (10.395,4.805) -- cycle;
  % impossible: below sqrt(d_star) by the previous lower bound (hatched), and above it below the curve by Theorem~\ref{thm:lower}
  \fill[red!12] (0.000,0.000) -- (0.000,5.805) -- (1.100,5.805) -- (1.100,4.805) -- (1.182,4.613) -- (1.264,4.433) -- (1.346,4.265) -- (1.426,4.107) -- (1.508,3.959) -- (1.590,3.819) -- (1.672,3.688) -- (1.754,3.565) -- (1.836,3.448) -- (1.918,3.338) -- (1.998,3.233) -- (2.080,3.135) -- (2.162,3.041) -- (2.244,2.952) -- (2.326,2.868) -- (2.408,2.788) -- (2.488,2.712) -- (2.570,2.640) -- (2.652,2.571) -- (2.734,2.505) -- (2.816,2.442) -- (2.898,2.382) -- (2.980,2.325) -- (3.060,2.270) -- (3.142,2.218) -- (3.224,2.168) -- (3.306,2.120) -- (3.388,2.074) -- (3.470,2.029) -- (3.552,1.987) -- (3.632,1.946) -- (3.714,1.907) -- (3.796,1.870) -- (3.878,1.834) -- (3.960,1.799) -- (4.042,1.766) -- (4.124,1.733) -- (4.204,1.702) -- (4.286,1.672) -- (4.368,1.644) -- (4.450,1.616) -- (4.532,1.589) -- (4.614,1.563) -- (4.694,1.538) -- (4.776,1.514) -- (4.858,1.490) -- (4.940,1.468) -- (5.022,1.446) -- (5.104,1.424) -- (5.186,1.404) -- (5.267,1.384) -- (5.348,1.365) -- (5.430,1.346) -- (5.512,1.328) -- (5.594,1.310) -- (5.676,1.293) -- (5.758,1.277) -- (5.839,1.261) -- (5.920,1.245) -- (6.002,1.230) -- (6.084,1.216) -- (6.166,1.201) -- (6.248,1.187) -- (6.330,1.174) -- (6.411,1.161) -- (6.492,1.148) -- (6.574,1.136) -- (6.656,1.123) -- (6.738,1.112) -- (6.820,1.100) -- (6.902,1.089) -- (6.982,1.078) -- (7.064,1.068) -- (7.146,1.057) -- (7.228,1.047) -- (7.310,1.037) -- (7.392,1.028) -- (7.473,1.018) -- (7.555,1.009) -- (7.636,1.000) -- (10.395,1.000) -- (10.395,0.000) -- cycle;
  \fill[pattern=north east lines,pattern color=red!50] (0.000,0.000) rectangle (10.395,1.000);
  \draw[red!70!black,line width=1.6pt] (1.100,4.805) -- (1.100,5.805);
  \draw[red!60!black] (0.000,1.000) -- (10.395,1.000);
  \draw[gray!65!black,line width=1.6pt] (1.100,4.805) -- (10.395,4.805);
  % axes
  \draw[->] (0.000,0.000) -- (10.655,0.000);
  \draw[->] (0.000,0.000) -- (0.000,6.118) node[above] {\small score queries};
  \node[below] at (5.748,-0.700) {\small score error amplification};
  \draw (1.100,0.000) -- ++(0,-0.1) node[below] {\small $\sqrt{\log\frac{d}{\delta\epsilon'}}$};
  \draw (7.636,0.000) -- ++(0,-0.1) node[below] {\small $\dstar^{1/4}$};
  \draw (0.000,1.000) -- ++(-0.1,0) node[left] {\small $\sqrt{\dstar}$};
  \draw (0.000,4.805) -- ++(-0.1,0) node[left] {\small $\dstar$};
  % this paper
  \draw[blue!70!black,line width=1.6pt] (1.100,4.805) -- (1.182,4.613) -- (1.264,4.433) -- (1.346,4.265) -- (1.426,4.107) -- (1.508,3.959) -- (1.590,3.819) -- (1.672,3.688) -- (1.754,3.565) -- (1.836,3.448) -- (1.918,3.338) -- (1.998,3.233) -- (2.080,3.135) -- (2.162,3.041) -- (2.244,2.952) -- (2.326,2.868) -- (2.408,2.788) -- (2.488,2.712) -- (2.570,2.640) -- (2.652,2.571) -- (2.734,2.505) -- (2.816,2.442) -- (2.898,2.382) -- (2.980,2.325) -- (3.060,2.270) -- (3.142,2.218) -- (3.224,2.168) -- (3.306,2.120) -- (3.388,2.074) -- (3.470,2.029) -- (3.552,1.987) -- (3.632,1.946) -- (3.714,1.907) -- (3.796,1.870) -- (3.878,1.834) -- (3.960,1.799) -- (4.042,1.766) -- (4.124,1.733) -- (4.204,1.702) -- (4.286,1.672) -- (4.368,1.644) -- (4.450,1.616) -- (4.532,1.589) -- (4.614,1.563) -- (4.694,1.538) -- (4.776,1.514) -- (4.858,1.490) -- (4.940,1.468) -- (5.022,1.446) -- (5.104,1.424) -- (5.186,1.404) -- (5.267,1.384) -- (5.348,1.365) -- (5.430,1.346) -- (5.512,1.328) -- (5.594,1.310) -- (5.676,1.293) -- (5.758,1.277) -- (5.839,1.261) -- (5.920,1.245) -- (6.002,1.230) -- (6.084,1.216) -- (6.166,1.201) -- (6.248,1.187) -- (6.330,1.174) -- (6.411,1.161) -- (6.492,1.148) -- (6.574,1.136) -- (6.656,1.123) -- (6.738,1.112) -- (6.820,1.100) -- (6.902,1.089) -- (6.982,1.078) -- (7.064,1.068) -- (7.146,1.057) -- (7.228,1.047) -- (7.310,1.037) -- (7.392,1.028) -- (7.473,1.018) -- (7.555,1.009) -- (7.636,1.000);
  \draw[red!60!black,line width=1.6pt] (7.636,1.000) -- (10.395,1.000);
  % labels
  \node[gray!65!black,align=center] at (5.748,5.305) {\small previous upper bound\\[-1pt]\small \cite{benton2024nearly,conforti2025kl,Chen+26HighAccDiffusion}};
  \node[red!60!black,align=center,inner sep=1pt,fill=white,fill opacity=0.85,text opacity=1,rounded corners=2pt] at (5.748,0.480) {\small previous lower bound\\[-1pt]\small \cite{xun2026query}};
  \node[blue!70!black,align=center] at (4.815,3.157) {\small achievable\\[-1pt]\small (Theorem~\ref{thm:main})};
  \node[red!60!black,align=center] at (1.650,1.900) {\small impossible\\[-1pt]\small (Theorem~\ref{thm:lower})};
  \draw[<->,black!70] (7.636,4.703) -- (7.636,1.102) node[midway,right,align=left] {\small quadratic\\[-1pt]\small acceleration};
\end{tikzpicture}
\caption{Trade-off between query complexity and score error amplification (measured under $\HH$), i.e., the factor multiplying $\epsilon_{\rm sc}$ in the Hellinger error bound to ensure $\eps'$ error guarantee, ignoring logarithmic factors. The gray region was achievable by previous work, and the blue region is achievable by Theorem~\ref{thm:main}. The red regions are impossible: below $\sqrt{\dstar}$ queries by \cite{xun2026query} (hatched), and above it, below the blue curve, by Theorem~\ref{thm:lower}.}\label{fig:tradeoff}
\end{figure}
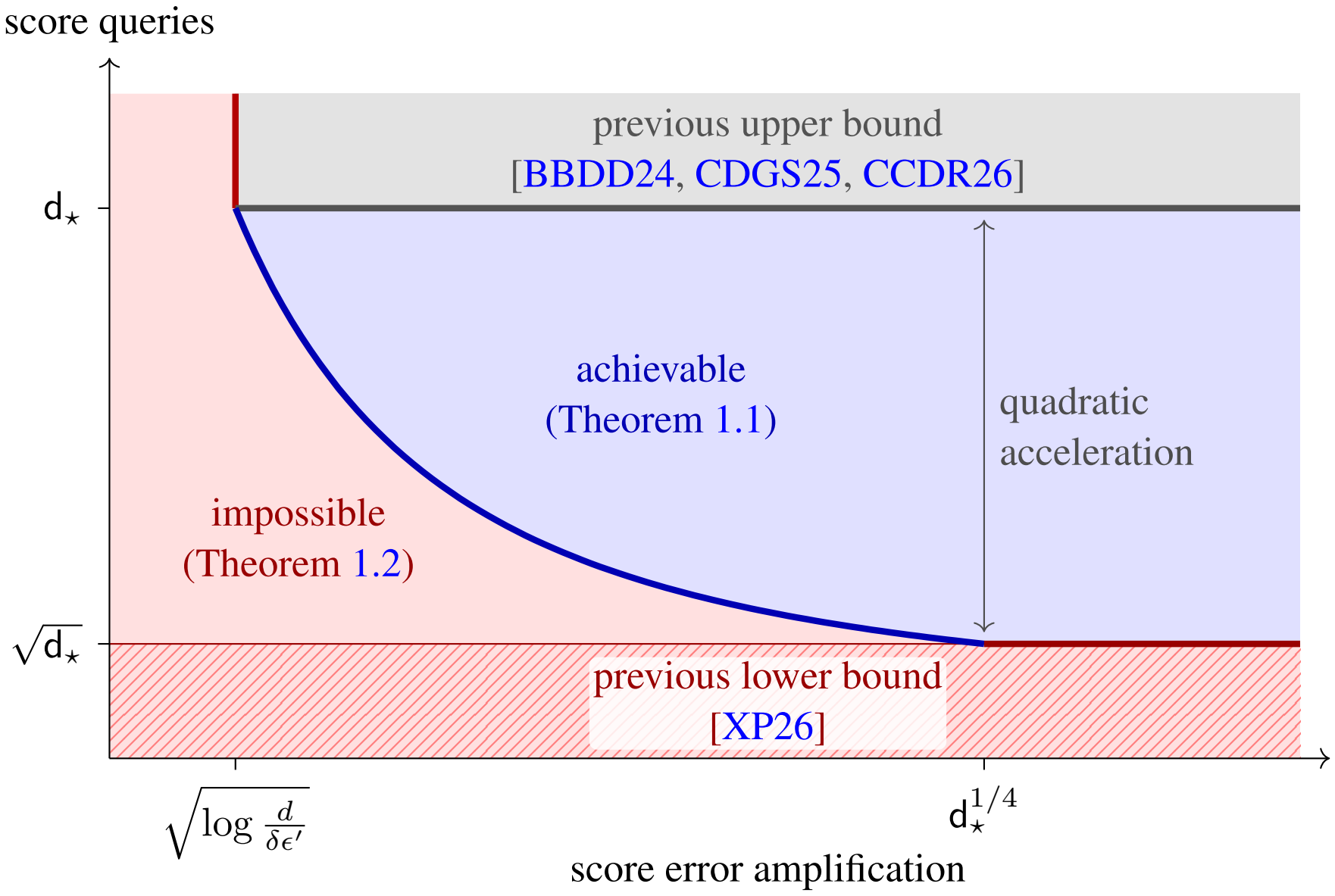

The parameter $\eta$ trades the number of queries against the sensitivity to score errors. Interestingly, it will be the diffusion coefficient of the reverse diffusion that our sampler simulates. At $\eta=1/\sqrt{\dstar}$, the sampler uses $\widetilde{O}(\sqrt{\dstar})$ queries and incurs error $\epsilon+\widetilde{O}(\dstar^{1/4}\epsilon_{\rm sc})$, whereas at $\eta = 1$, it uses $\widetilde{O}(\dstar)$ queries and incurs error $\epsilon+\widetilde{O}(\epsilon_{\rm sc})$, see Figure~\ref{fig:tradeoff}.
The former matches the lower bound of~\cite{xun2026query}, up to logarithmic factors, in dimension dependence. The latter recovers the result of~\cite{Chen+26HighAccDiffusion}. We also prove that this trade-off between dimension dependence and score estimation error is optimal in the worst case:

\begin{theorem}[Lower bound]\label{thm:lower}
  \textup{(i)} Let $d\ge1$, $0<\delta,\eta\le1$ and $0<\esc\le\sqrt\eta/10$. Any sampler $\mathcal A$ guaranteeing $\HH(\hat\pi,\pi_\delta)\le\esc/\sqrt\eta$ for all inputs has worst-case expected query count
  \begin{equation}\label{eq:main}
    \mathcal Q(\mathcal A)\gtrsim\max\left\{\sqrt{\frac{d}{\log(e/\esc)}}\,,\;d\eta\right\}\,.
  \end{equation}
  \textup{(ii)} For $0<\eps'\le1/10$, guaranteeing error at most $\eps'$ for all inputs requires $\esc\lesssim\eps'/\sqrt{\log(d/(\delta\eps'))}$ in Hellinger distance and $\esc\lesssim\eps'/\sqrt{\log(e d/\delta)}$ in TV distance, even with unlimited queries.
\end{theorem}

We refer interested readers to our full paper on \href{https://github.com/optimal-diffusions}{GitHub} for a more in-depth investigation, including extension to a broader class of score-based algorithms with additional knowledge of the data distribution and stronger score oracles. All appendix references point to this full paper.

\subsection{Overview of proof}

Here we provide a bird's-eye view of the algorithm and analysis. Throughout this overview and the remainder of the paper, it will be convenient to adopt the parametrization $Y_u \triangleq e^u X_0$ and $q_u \triangleq \mathrm{law}(Y_u + G)$ for $X_0\sim \pi$ and $G\sim \mathsf{N}(0,I)$. Our sampler simulates the reverse diffusion
\begin{equation}
    \mathrm{d}Z_u = [(1+\eta)\mathsf{m}_u(Z_u) - \eta Z_u]\,\mathrm{d}u + \sqrt{2\eta} \mathrm{d}B_u\,, \qquad \mathsf{m}_u(x) \triangleq \mathbb{E}[Y_u \mid Y_u + G = x]\,,
\end{equation}
where the posterior mean $\mathsf{m}_u$ can be obtained from the score by Tweedie's formula. Whereas the extremes of $\eta = 0$ (the probability flow ODE) and $\eta = 1$ (the standard reverse SDE) have been studied extensively in this literature, and intermediate choices of $\eta$ are common in practice~\cite{karras2022elucidating, song2021denoising, albergo2025stochastic}, to our knowledge ours is the first work to show that an intermediate choice of diffusion coefficient provably helps, specifically to trade off between query complexity and score robustness.

\paragraph{Motivation: critical windows and the lower bound of~\cite{xun2026query}.} As a warm-up, we first consider the lower bound construction from~\cite{xun2026query} that shows $\widetilde\Omega(\sqrt{d})$ queries are necessary. In this construction, the data distribution is a random code of \emph{unknown rate} over the Boolean hypercube, with an associated \emph{noise threshold} such that unless one queries the score at a noise level close to this threshold, there is an estimate for the score which is accurate yet reveals no information about the support of the code. \cite{xun2026query} showed that the informative range of noise levels at which a query reveals something about the support occupies a fraction $\widetilde O(1/\sqrt{d})$ of the relevant range, implying their $\widetilde\Omega(\sqrt{d})$ query lower bound. This informative range of noise levels is closely related to the \emph{critical window / speciation} phenomenon; see Section~\ref{sec:related} for further discussion. 

Prior work~\cite{chen2026parallelism} showed a matching upper bound by devising an algorithm for locating this informative range of noise levels in random codes, at which point it is straightforward to produce a sample by making a small number of queries outside of this range and expending $\Theta(\sqrt{d})$ queries to finely simulate the reverse diffusion over this range. This echoes the approach we will take in this paper, the key difference being that in our setting we will need to know when to set the step size finely for \emph{general distributions} rather than just random codes. For general distributions, the picture is not so simple that there is merely one critical range of noise levels that we have to identify; instead, we will somehow need a way to dynamically adapt the step size based on information collected over the course of sampling.

\paragraph{Frobenius norm of the posterior covariance.} To motivate our step size selection scheme, recall that along the reverse diffusion, the iterates correspond to noisy observations of samples $X_0 \sim \pi$. Conditioned on such an iterate, it is natural and standard to consider the \emph{posterior} over $X_0$. Our key finding is, informally, that \emph{one should take steps of size inversely proportional to the \underline{Frobenius norm of the posterior covariance} $\Sigma_u(x) \triangleq \mathrm{Cov}(Y_u \mid Y_u + G = x)$}. Indeed, as Figure~\ref{fig:codebook} shows, in the random code example, this quantity spikes within the critical window.

\input{figs/critical_window}

The Frobenius norm of the posterior covariance is not new to this literature. For one, the posterior covariance is directly related to the local sensitivity of the drift, by second-order Tweedie's formula. In addition, by Girsanov's theorem, one can show that for the standard reverse SDE ($\eta=1$) with the conditional mean of $X_0$ frozen at the start of the step and the linear drift integrated exactly, the KL divergence between the continuous-time process and the sampler over a small time step of length $h$ can be bounded by
\begin{equation}
  \KL_{\text{one step}} \lesssim h\int^{s + h}_s \mathbb{E}\|\Sigma_u\|^2_F\,\mathrm{d}u\,. \label{eq:KLperstep}
\end{equation}
By chain rule for KL, the sampler's error adds across steps, so the overall KL error achieved by the sampler across all steps is $\lesssim h\int^{u_{\max}}_{u_{\min}} \mathbb{E}\|\Sigma_u\|^2_F\,\mathrm{d}u$ for $u$ ranging over all noise levels traversed by the sampler. As shown in prior work~\cite{benton2024nearly,conforti2025kl}, the I-MMSE relation implies that this integral is $\widetilde{O}(d)$,\footnote{In fact, by a standard trick, we can even bound this integral by $\widetilde{O}(d_{\star})$. In this work, we use the same trick, but in the overview below we do not belabor this point and simply work with the ambient dimension $d$.} so that by taking steps of size $h = \widetilde{O}(\epsilon^2/d)$, the sampler achieves KL error $\epsilon^2$.

This schedule is \emph{non-adaptive}, with steps scaling inversely with the \emph{squared} Frobenius norm of the posterior covariance \emph{averaged over time}. Under this proof strategy, adapting the step size would not help because we can have $\norm{\Sigma_u}^2_F = \Theta(d)$ for a constant fraction of noise levels, e.g., in the random code example, which would necessitate steps of size $O(1/d)$ over those noise levels.

\paragraph{A new predictor-corrector scheme.} We sidestep this by mitigating the additive accumulation of single-step errors across time windows coming from chain rule. Our main technical result is that over a window $[s, s+h]$, if $h \lesssim 1/\|\Sigma_s\|_F$, then\footnote{Technically we also require that $h\lesssim \min(1/\sqrt{d}, 1/(\eta d))$, which we explain later.} there is an algorithm for simulating the continuous-time process over that window to \emph{high accuracy} using only polylogarithmically many score queries. This high-accuracy guarantee renders the additive accumulation of errors across time windows benign, because the per-step error improves from Eq.~\eqref{eq:KLperstep} to $2^{-\Theta(\ell)}$. Furthermore, if we could truly set the step size $h \lesssim 1/\|\Sigma_s\|_F$, then the query complexity would scale as the integral
\begin{equation}
  \int^{u_{\max}}_{u_{\min}} \mathbb{E} \|\Sigma_u\|_F \,\mathrm{d}u \le (u_{\max} - u_{\min})^{1/2} \cdot \Bigl(\int^{u_{\max}}_{u_{\min}} \mathbb{E} \|\Sigma_u\|^2_F \,\mathrm{d}u\Bigr)^{1/2} = \widetilde{O}(\sqrt{d})\,, \label{eq:l1}
\end{equation}
as desired.

To achieve high-accuracy simulation over $[s,s+h]$, it may be tempting to leverage the method of~\cite{Chen+26HighAccDiffusion}. Similar to our approach, that work achieved polylogarithmic dependence on $1/\epsilon$ and leveraged a subtle form of rejection sampling. But this approach does not suffice for our purposes because it requires simulating the standard reverse SDE ($\eta = 1$) over time windows of length $O(1/d)$, over which the posterior remains sufficiently stable for rejection sampling to be possible. Over length $h = O(1/\|\Sigma_u\|_F)$ which can be as large as $\Theta(1/\sqrt{d})$, however, we cannot guarantee this stability.

Our approach instead rests upon the following interpretation of the continuous-time process with diffusion coefficient $\eta$. Over a small window of length $h$, running this process is the same, up to first order, as running the probability flow ODE for time $(1 - \eta)h$ and then the \emph{standard} reverse SDE for time $\eta h$. 

Our approach is to first implement a \emph{predictor} that simulates the probability flow ODE component, using piecewise polynomial extrapolation (see Figure~\ref{fig:predictor} and Section~\ref{sec:extrapolation}). This is somewhat reminiscent of prior work using quadrature and Picard iteration~\cite{gatmiry2026highaccuracy} to simulate the probability flow ODE. We then use the piecewise polynomial approximation to the ODE curve to construct a Gaussian \emph{reference process} that simulates the full window to small constant error (see Section~\ref{sec:reference}). Finally we implement a \emph{corrector} which takes this reference process and rapidly refines it to a high-accuracy simulation of the full window by rejection sampling with an estimate of the likelihood ratio between the true continuous-time process and the reference process. This likelihood ratio is estimated using the \emph{parametrix method}, which constructs a series expansion for the law of the continuous-time process around the reference process using Duhamel's formula (see Lemma~\ref{lem:parametrix}). To our knowledge, this is the first time that the parametrix method has been used in the diffusion models literature. We defer a more detailed overview of these ingredients to Sections~\ref{sec:predictor} and~\ref{sec:corrector}.

\paragraph{Role of $\eta$ and ideal choice of $h$.} We now describe how to set $\eta$ and $h$ to achieve our main guarantee. First, as we discuss at length in Section~\ref{sec:advance_observe}, from the stochastic localization perspective, running the standard reverse SDE for duration $\eta h$ is equivalent to conditioning on an additional \emph{weak observation} $\sqrt{e^{2\eta h}-1}\,Y_s + G'$ with $G' \sim \mathsf{N}(0,I)$, of the clean sample $X_0$ that the sampler is localizing towards. Importantly, because the standard reverse SDE is only run for time $\eta h$, again by I-MMSE we see that this weak observation tilts the posterior on the clean sample in KL by $O(\eta h \tr \Sigma_s)$, so we must take $h \lesssim 1/(\eta d)$ to ensure this tilt is mild. This is where a smaller choice of $\eta$ is essential: if we took the standard choice of $\eta = 1$, then this would recover the usual $O(d)$ query complexity.

In addition, the weak observation shifts the posterior mean by roughly $\sqrt{2\eta h}\Sigma_s \omega$ for $\omega\sim \mathsf{N}(0,I)$ (see Eq.~\eqref{eq:muaw} and Lemma~\ref{lem:posteriorshift}). The norm of this posterior mean shift is typically $\Theta(\sqrt{\eta h} \norm{\Sigma_s}_F)$, which will motivate us to take $h \lesssim 1/\|\Sigma_s\|_F$. To see this, note that the corrector requires, among other things, that the reference process achieve small constant KL error. If the drift of the reference process and the drift of the continuous-time process differ in $L^2$ by $R$, then another application of Girsanov's theorem shows that the KL error achieved by the reference process is $\lesssim hR^2 / \eta$, so we must have that $R \lesssim \sqrt{\eta / h}$. There are several sources of error that contribute to $R$ (see Section~\ref{sec:drift_diff}), including the error of the predictor as well as the posterior mean shift induced by the weak observation. The former is negligible because the piecewise polynomial approximation computed by the predictor can be made highly accurate, whereas the latter dominates and has norm $O(\sqrt{\eta h}\cdot \|\Sigma_s\|_F)$, and is what constrains the step size. So solving for $h$ in
\begin{equation}
  \sqrt{\eta h}\cdot \|\Sigma_s\|_F \lesssim \sqrt{\eta/h}
\end{equation}
yields the desired step size condition of $h \lesssim 1/\|\Sigma_s\|_F$. This condition is also needed in other parts of the argument, for instance to ensure that $\|\Sigma_u\|_F$ remains $O(1/h)$ throughout the window. Most subtly, it is also needed to control higher-order derivatives of the velocity throughout the window (see Definition~\ref{def:regular} and Section~\ref{sec:regularity}), which is essential for ensuring that the piecewise polynomial extrapolation is accurate. This higher-order derivative control is the most technically involved part of the entire argument, requiring an analytic continuation argument via Picard iteration so as to invoke Cauchy's estimate; we defer the details of this to Appendix~\ref{app:complex}.

Finally, as the typical value of $\|\Sigma_s\|_F$ is of order $\sqrt{d}$, balancing the two constraints of $h \lesssim 1/\|\Sigma_s\|_F$ and $h \lesssim 1/(\eta d)$ suggests that we should take $\eta \lesssim 1/\sqrt{d}$. Why not simply take $\eta = 0$? Note that in the application of Girsanov's theorem, in the presence of score error there is an additional term scaling with $h \epsilon^2_{\rm sc}/\eta$. This term cannot be corrected for and accumulates over the course of the entire sampling algorithm, contributing $\widetilde{O}(\epsilon^2_{\rm sc}/\eta)$ in KL and thus $\widetilde{O}(\epsilon_{\rm sc} / \sqrt{\eta})$ in Hellinger, yielding the score error term in the bound of Theorem~\ref{thm:main}.

\paragraph{Adaptive step size selection.} The above discussion assumed that the Frobenius norm of the posterior covariance was known \emph{a priori}, but in actuality this needs to be estimated. One might attempt to do this by finite differencing, using the fact that $\Sigma_s$ is the Jacobian of the posterior mean, but under the mere assumption of $L_2$-bounded score error, this need not yield an accurate estimate. Instead, we use the fact that a small Euler-Maruyama step shifts the posterior mean approximately by a Gaussian whose covariance is proportional to $\Sigma^2_s$ (see Section~\ref{sec:advance_observe}). So sampling multiple such Euler-Maruyama steps and averaging the squared norms of these posterior mean shifts allows us to approximate $\|\Sigma_s\|_F$ with a small number of score queries. There are some additional details about only ever picking the step sizes from a dyadic grid (see Figure~\ref{fig:grid}) in order to ensure that the query complexity can be formally related to the $L_1$ integral in Eq.~\eqref{eq:l1}; we defer these details to Sections~\ref{sec:permitted} and~\ref{sec:L1}.

\subsection{Related work}
\label{sec:related}

\paragraph{Discretization analysis for diffusion models.}
\leavevmode{The works~\cite{chen2023sampling,LeeLuTan23SGMGeneral} introduced the framework that we adopt, under essentially minimal assumptions: $\pi$ has finite second moment (normalized here to $\mathbb E\|X_0\|^2\le d$), and the score error is controlled in $L^2$, as in Eq.~\eqref{eq:oracle-u}. They showed that polynomially many score queries suffice to sample from $\pi_\delta$. Many subsequent works improve these bounds, some under stronger assumptions such as Lipschitz scores, or with parallel computation; we do not survey them here and refer the reader to the recent works of~\cite{zhang2025sublinear,jiao2026optimal} for more detailed discussion, as well as the work of~\cite{jiao2024instance} which obtained the strongest known dimension dependence in this regime.}
 
{Under the minimal assumptions, the previous state of the art bounds were given by~\cite{benton2024nearly,conforti2025kl}, who showed that $\widetilde{O}(d/\epsilon^2)$ score queries suffice to achieve $\epsilon^2$ error in $\KL$; see~\cite[Chapter~12]{Chewi26Book} for an exposition of the proof. Next, \cite{li2025odt} improved the rate to $\widetilde{O}(d/\epsilon)$ for $\epsilon$ error in $\TV$, and~\cite{Chen+26HighAccDiffusion} improved the dependence on $1/\epsilon$ to polylogarithmic, i.e., $\widetilde{O}(d)$ score queries suffice. In all of these results, the final sampling error is bottlenecked by the score error $\epsilon_{\rm sc}$. On the lower bound side, \cite{xun2026query} showed that $\widetilde{\Omega}(\sqrt{d})$ score queries are necessary for some distributions, and~\cite{chen2026optimal} showed that masked diffusion models require $\Omega(d)$ queries to approximately sample from general distributions.}

{Several works bound the number of steps in terms of the intrinsic dimension rather than $d$~\cite{li2024adapting,potaptchik2025linear,huang2024denoising}; in particular, \cite{Chen+26HighAccDiffusion} uses $\widetilde{O}(\dstar)$ score queries for the intrinsic dimension $\dstar$ in Eq.~\eqref{eq:intrinsic-dimension}.}

\paragraph{Critical windows.}
\leavevmode{Diffusion models decide specific features of their output, such as the class of an image, during narrow time intervals of the generation process, which~\cite{li2024critical} termed \emph{critical windows}. This phenomenon was analyzed in the statistical physics literature as symmetry breaking or as a phase transition for explicit data models~\cite{raya2023spontaneous,biroli2024dynamical,sclocchi2025phase}. The work~\cite{li2024critical} gave non-asymptotic bounds on critical windows for mixtures of strongly log-concave distributions, and~\cite{li2025blink} showed, using stochastic localization, that critical windows arise generically as the generation process localizes to a subpopulation of the distribution. This literature is extensive and a more thorough discussion can be found in~\cite{chen2026parallelism}.}

{Critical windows also govern the parallelism of diffusion language models: \cite{chen2026parallelism} showed that for a family of random empirical measures, about $\sqrt{d}$ forward passes are necessary and sufficient for Gaussian and uniform diffusion, whereas masked diffusion can require about $d$, because of its narrower critical windows. In our setting, the posterior covariance is large inside critical windows, where our sampler takes short steps, and our lower bound, similar to~\cite{xun2026query}, hides the location of the critical window from the sampler.}

\paragraph{{Parametrix method and exact simulation of diffusions.}} {The parametrix method~\cite{bally2015probabilistic,andersson2017unbiased,henry2017unbiased} expands the law of an SDE around that of a simpler reference process, and it leads to unbiased simulation schemes for SDEs. The recent exact simulation algorithm of~\cite{blanchet2026exact} combines randomized parametrix expansions with acceptance--rejection; the constants in its cost bounds depend on the dimension in an unspecified way. The work~\cite{chen2026exact} performs rejection sampling over path space using an unbiased estimator of the It\^o integral in Girsanov's theorem, which requires additional structure of the drift. Our corrector also builds on the parametrix method, and it requires only that the drift difference be bounded.}

\paragraph{Concurrent work.} After obtaining the main result on September 15, 2026 with a frontier model, after an extended period of simplification, digestion and polishing, we made preliminary versions of our upper- and lower-bound manuscripts publicly \href{https://github.com/optimal-diffusions}{available} on December 4. On December 16, Wang and Zhang~\cite{wang2026scoreaccuracyquerycomplexity} submitted a preprint establishing the same guarantee as our work in the case of distributions supported on $[-R,R]^d$. Their sampler, like ours, combines adaptive step sizes based on Frobenius norm of the posterior covariance, high-order prediction of the probability flow, and a parametrix correction. Our upper bound works for general distributions with bounded second moment and adapts to intrinsic dimension. For the lower bound, they also split mass across codebooks of known sizes and use a cutoff on each codeword’s likelihood ratio to make informative score queries rare.

\subsection{Roadmap}

In Section~\ref{sec:prelims} we provide basic technical preliminaries and notation. In Section~\ref{sec:advance_observe}, we present an interpretation of the reverse SDE in terms of weak Gaussian observations; this perspective is standard in the literature on stochastic localization but essential to our algorithm and analysis. In Sections~\ref{sec:predictor} and~\ref{sec:corrector} we present the main components of our algorithm, namely the predictor step based on piecewise polynomial extrapolation, and the corrector step based on the parametrix method. In Section~\ref{sec:selector}, we present our simple method for adaptive step size selection. In Section~\ref{sec:count}, we bound the number of queries that our algorithm makes by relating it to the average Frobenius norm of the posterior covariance over the course of the continuous-time process. Finally, in Section~\ref{sec:overiew_lbd}, we overview the proof of our matching lower bound showing that the trade-off we achieve between query complexity and robustness to score error is nearly optimal.

\section{Preliminaries}
\label{sec:prelims}

\subsection{Scores and posteriors} Given $X_0 \sim \pi$ and $G\sim\mathsf{N}(0,I)$ independent of $X_0$, let
\begin{equation}
    Y_u = e^u X_0\,, \qquad q_u \triangleq \mathrm{law}(Y_u + G)\,, \qquad \pi_r\triangleq\law(X_0+\sqrt r\,G)\,.
\end{equation}
In particular, as the time parameter $u$ increases, the signal-to-noise ratio increases.

The scores $\nabla \log q_u$ are related to the scores $\mathsf s_r$ of $\pi_r$ via
\begin{equation}
    \nabla \log q_u(x) = e^{-u} \mathsf s_{e^{-2u}}(e^{-u} x)\,. \label{eq:score_relation}
\end{equation}
Given $Y_u + G = x$, the posterior over $X_0$ is given by $\nu_{\lambda, \sqrt{\lambda} x}$ for $\lambda = e^{2u}$ and
\begin{equation}
    \nu_{\lambda,z}(\mathrm{d}x_0) \propto \exp\Bigl(-\frac{\lambda}{2}\,\|x_0\|^2 + \langle z, x_0\rangle\Bigr)\,\pi(\mathrm{d}x_0)\,. \label{eq:nudef}
\end{equation}
We will use the notation $\mathbb{E}_{u,x}$ to denote expectation over $\nu_{e^{2u}, e^u x}$.

Define the posterior mean and covariance of the signal by
\begin{equation}
    \mathsf m_u(x) \triangleq \mathbb{E}[Y_u \mid Y_u + G = x]\,, \qquad \Sigma_u(x) \triangleq \mathrm{Cov}(Y_u \mid Y_u + G = x)\,,
\end{equation}
recalling from the first- and second-order Tweedie identities that 
\begin{equation}
    \nabla \log q_u(x) = \mathsf m_u(x) - x \,, \qquad D\mathsf m_u(x) = \Sigma_u(x)\,.    
\end{equation}
Under the conversion in Eq.~\eqref{eq:score_relation}, we can reparametrize the score estimates $\hat{\mathsf s}_r$ to obtain estimates $\hat{\mathsf m}_u$ for $\mathsf m_u$:
\begin{equation}
    \hat{\mathsf m}_u(x) \triangleq x + e^{-u}\,\hat{\mathsf s}_{e^{-2u}}(e^{-u}x)\,.
\end{equation}
Thus, the assumption of accurate score estimates becomes
\begin{equation}
    \sup_{u\le \frac{1}{2}\log(1/\delta)} \E_{q_u}\|\hat{\mathsf m}_u - \mathsf m_u\|^2 \le \epsilon^2_{\rm sc}\,. \label{eq:oracle-u}
\end{equation}
\subsection{Reverse diffusion}
For noise strength $\eta > 0$, the \emph{reverse SDE} is given by
\begin{equation}
    \mathrm{d}Z_u = [(1 + \eta)\mathsf m_u(Z_u) - \eta Z_u]\,\mathrm{d}u + \sqrt{2\eta}\,\mathrm{d}B_u\,. \label{eq:sde}
\end{equation}
In this work, we will run the reverse SDE from time $u_{\min} \triangleq -\frac{1}{2}\log(4d/\epsilon^2)$ to time $u_{\max} \triangleq \frac{1}{2}\log(1/\delta)$, denoting the overall duration by $T \triangleq u_{\max} - u_{\min} \le \ell$.
The reverse diffusion has the property that for any $u_{\min} \le u_0 < u_1 \le u_{\max}$, if $Z_{u_0} \sim q_{u_0}$, then $Z_u \sim q_u$ for every $u\in[u_0, u_1]$.

When $\eta = 0$, the above SDE recovers the \emph{probability flow ODE}, and when $\eta = 1$, it recovers the reverse SDE for DDPMs, henceforth called the \emph{standard reverse SDE}. In general, the above SDE decomposes into a \emph{flow} component and a \emph{diffusion} component:
\begin{equation}
    \mathrm{d}Z_u = \underbrace{(1-\eta)\, \mathsf m_u(Z_u)\,\mathrm{d}u}_{\rm probability~flow} + \underbrace{\bigl[\eta\, (2\mathsf m_u(Z_u) - Z_u)\,\mathrm{d}u + \sqrt{2\eta}\,\mathrm{d}B_u\bigr]}_{\rm reverse~diffusion}\,. \label{eq:combo}
\end{equation}

For background on DDPMs, see Appendix~\ref{sec:ddpm}. Our convention for the reverse SDE differs slightly from the one in the literature, but the two are related by a change of variables; see Appendix~\ref{sec:ddpm} for its derivation.

To achieve sublinear query complexity, it will be crucial to take $\eta$ to be small and non-zero.

\subsection{Notation}

In various places in the analysis, we will use the quantity
\begin{equation}
    \sigma \triangleq c/\ell\,,
\end{equation}
where $c$ is a small absolute constant, to keep track of quantities which are smaller than any constant by a logarithmic factor.

\paragraph{Intrinsic dimension.}
The dimension dependence is measured by the covering-based intrinsic dimension of \cite[Definition~4.1]{Chen+26HighAccDiffusion}. For $S\subseteq\R^d$ and $\varrho>0$, let $\mathcal N(S,\varrho)$ be the smallest number of closed balls of radius $\varrho$ covering $S$. We define the intrinsic dimension of $\pi$ as
\begin{equation}\label{eq:intrinsic-dimension}
  \dstar\deq1\vee\inf_{\varrho>0}\,\Bigl[\log\mathcal N(\supp\pi,\varrho)+\frac{\varrho^2}{\delta}\Bigr] \wedge d\,.
\end{equation}
By definition, $\dstar\leq d$ is bounded by the ambient dimension.

\paragraph{Divergences and norms.}
For probability measures $\mathsf P,\mathsf Q$ with densities $p,q$ relative to a common dominating measure, $\TV(\mathsf P,\mathsf Q)\deq\frac12\int\,\abs{p-q}$, $\KL(\mathsf P\,\|\,\mathsf Q)\deq\int p\log(p/q)$, and
\begin{equation}\label{eq:hellinger-normalization}
  \HH^2(\mathsf P,\mathsf Q)\deq\int(\sqrt p-\sqrt q)^2\,.
\end{equation}
We use $\TV\le\HH$, $\HH^2\le2\TV$, and $\HH^2\le\KL$. The law of a random variable is $\law(\cdot)$.

We write $\|\cdot\|_{\rm F}$ and $\|\cdot\|_{\rm op}$ for the Frobenius and operator norms of a matrix. For $R>0$, $\Pi_R$ is the Euclidean projection onto the closed ball of radius $R$ about the origin. 

\section{Gaussian observations and the standard reverse SDE}
\label{sec:advance_observe}

A key concept central to the stochastic localization perspective on diffusion models is that the standard reverse SDE simulates a sequence of weak \emph{observations} of a latent \emph{signal} $X_0 \sim \pi$. This perspective will also be central to our analysis. In Section~\ref{sec:obs_basics} and Section~\ref{sec:simulate_obs} we review the basics of this interpretation. The calculation in the latter section in particular will be reused extensively throughout this work. Finally, in Section~\ref{sec:perturbation}, we quantify how the posterior shifts under an additional observation.

\subsection{Weak Gaussian observations}
\label{sec:obs_basics}

We first define the notion of \emph{weak observation} that forms the basis of our interpretation of the reverse SDE:

\begin{definition}
    Given $X_0 \sim \pi$, we say that $x = \lambda X_0 + \sqrt{\lambda}\omega$ for $\omega\sim \mathsf{N}(0,I)$ independent of $X_0$ is an \emph{observation of $X_0$ at precision $\lambda$}.
\end{definition}

Given an observation $x$ of $X_0$ at precision $\lambda$, the posterior on $X_0$ is given by $\nu_{\lambda, x}$ from Eq.~\eqref{eq:nudef}.

\begin{proposition}\label{prop:compose}
    Given observations $x,x'$ of $X_0$ at precisions $\lambda,\lambda'$ whose noises $\omega,\omega'$ are independent of each other and of $X_0$, the posterior on $X_0$ is given by $\nu_{\lambda + \lambda', x + x'}$.
\end{proposition}

In other words, the composition of two observations is equivalent to a single observation with precision given by the sum of the precisions thereof.

We can relate this picture to the standard reverse SDE as follows. Starting from iterate $Z_u$ at time $u$ and running to time $u'$, note that:
\begin{itemize}
    \item The iterate $Z_u$ provides an observation $e^u Z_u$ at precision $\lambda = e^{2u}$.
    \item Advancing from $Z_u$ to $Z_{u'}$ is equivalent to conditioning on an extra observation $\lambda' X_0 + \sqrt{\lambda'} \omega$ at precision $\lambda' = e^{2u'} - e^{2u}$, conditionally independent of $e^uZ_u$ given $X_0$.
\end{itemize}
More precisely, the posterior on $X_0$ conditioned on the resulting iterate $Z_{u'}$ is equivalent to taking the posterior on $X_0$ conditioned on $Z_u$, and additionally conditioning on this observation at precision $\lambda'$.

\subsection{Simulating the reverse SDE via weak extra observations}
\label{sec:simulate_obs}

Taken together, we can write the transition of the standard reverse SDE in closed form. Write 
\begin{equation}
    a \triangleq \lambda' / \lambda = e^{2(u'-u)} - 1 \qquad \text{and} \qquad b \triangleq \sqrt{1 + a} = e^{u'-u}\,.
\end{equation}
We will refer to $a$ as the \emph{relative precision} as it is the precision of the extra observation relative to that of $e^u Z_u$. By Proposition~\ref{prop:compose}, $e^{u'} Z_{u'}$ thus provides the observation 
\begin{equation}
    e^u Z_u + ae^{2u}X_0 + \sqrt{a} e^u \omega    
\end{equation}
at precision $\lambda + \lambda' = e^{2u'}$. This on its own is insufficient to actually \emph{simulate} the reverse SDE because the latent $X_0$ is unknown. Instead, we replace $e^u X_0$ by a known \emph{proxy} $\beta$ obtained by querying the score oracle. Solving for $Z_{u'}$ in terms of $Z_u$ and starting from an iterate $y$ in place of $Z_u$ gives rise to the update rule
\begin{equation}
    y' = \frac{y + a\beta + \sqrt{a}\omega}{b}\,, \label{eq:EM}
\end{equation}
which, for $\beta=\mathsf m_u(y)$, is an Euler--Maruyama step in the variable $e^u Z_u$ with time parameter $e^{2u}$, followed by multiplication by $e^{-u'}$. We refer to $y'$ as the \emph{weak extra observation of $y$ with relative precision $a$ and proxy $\beta$}.

\subsection{Posterior shift under a weak extra observation} 
\label{sec:perturbation}

Next, we quantify how such an extra observation shifts the posterior mean. The posterior $\nu_{\rm after} = \nu_{e^{2u'}, e^{u'}y'}$ on $X_0$ after the weak observation~\eqref{eq:EM} is given by tilting the posterior $\nu_{\rm before} = \nu_{e^{2u},e^uy}$ before the weak observation by $\exp(\langle a\beta + \sqrt{a}\omega, Y_u\rangle - \frac{a}{2}\,\|Y_u\|^2)$. Writing 
\begin{equation}
    U = U_{u,y} \triangleq Y_u - \mathsf m_u(y)\,, \qquad \beta^\circ\triangleq \beta - \mathsf m_u(y)\,,     
\end{equation}
we have
\begin{equation}
    \nu_{\rm after} \propto \nu_{\rm before}\, e^{\Psi_a}\,, \qquad  \Psi_a\triangleq \sqrt{a}\,\langle\omega, U\rangle - \frac{a}{2}\,\|U\|^2 + a\,\langle \beta^\circ, U\rangle\,. \label{eq:Psia}
\end{equation}
Scaling $\mathsf m_{u'}(y')$ down by a factor of $b$ to match the scale of $\mathsf m_u(y)$, we can write their difference as
\begin{equation}
    b^{-1}\mathsf m_{u'}(y') - \mathsf m_u(y) = \mu_a(\omega)\,, \qquad \mu_a(\omega) \triangleq\frac{\E_{\nu_{\rm before}}[U\, e^{\Psi_a}]}{\E_{\nu_{\rm before}} e^{\Psi_a}}\,. \label{eq:muaw}
\end{equation}
To leading order, $e^{\Psi_a} \approx 1 + \sqrt{a}\,\langle \omega, U\rangle$, and $\mathbb{E}_{\nu_{\rm before}}U = 0$, so 
\begin{equation}
    \mu_a(\omega) \approx \sqrt{a}\, \Sigma_u(y)\,\omega\,.
\end{equation}
Under this heuristic reasoning, the posterior mean shift has scale dictated by the \emph{Frobenius norm} of the posterior covariance. More formally, we have the following estimates.

\begin{lemma}\label{lem:posteriorshift}
    Let $U$ be a centered random vector. Given $\beta^\circ\in\R^d$, define $\Psi_a$ as in Eq.~\eqref{eq:Psia} and $\mu_a(\omega)$ as in Eq.~\eqref{eq:muaw}.
    Denote by:
    \begin{itemize}
        \item $\Sigma$: the covariance of $U$;
        \item $\widetilde{\Sigma}_a(\omega)$: the ``tilted'' covariance of $U$, namely the covariance under the law of $U$ with tilt $\propto e^{\Psi_a}$. 
    \end{itemize}
    Let $L \triangleq 1 \vee \|\Sigma\|_{\rm F}$, and suppose that for constants $c, C$, we have $\|\beta^\circ\| \le C\sqrt{D}$ and $\log\E \,e^{c\|U\|^2} \le CD$. There are constants $c', C' > 0$ depending only on $c, C$ such that for $\omega\sim\mathsf{N}(0,I)$, any $p \ge 2$ and $a \le \frac{c'}{pD}$,
    \begin{equation}
        \|\mu_a(\omega)\|_{L^p(\omega)} \le C'\sqrt{ap}L\,, \qquad \|\mu_a(\omega) - \sqrt{a} \Sigma\omega\|_{L^p(\omega)} \le C'ap\sqrt{D}L\,, \qquad \bigl\|\norm{\widetilde{\Sigma}_a(\omega)}_{\rm F}\bigr\|_{L^p(\omega)} \le C'L\,.
    \end{equation}
\end{lemma}

\noindent For instance, when $p$ is of constant order, this implies that for $a\ll 1/D$ the posterior mean shift is $O(\sqrt a\,L)$ in $L^p(\omega)$, and the Frobenius norm of the tilted covariance is $O(L)$ in the same norm, where $L=1\vee\|\Sigma\|_{\rm F}$.

This requires bounds on the typical magnitudes of $\beta^\circ$ and $U$. The proof shows that these conditions hold with overwhelming probability for the iterates $y$ encountered during our sampling algorithm.
We defer the details to Appendix~\ref{app:typical}. 

\section{Predictor}
\label{sec:predictor}

Fix an iterate $x$ at time $s$ and a step size $h$, with $s + h \le u_{\max}$ and
\begin{equation}
    \frac{\sigma}{2D} \le h \le \frac{\sigma}{N}\,, \label{eq:admissible}
\end{equation}
where $N\triangleq\max\{\sqrt D,\eta D\}$. In this section and the next, we describe how to approximately simulate the reverse SDE over $[s, s+h]$ starting at $x$. We defer discussion of how $h$ is chosen to Section~\ref{sec:selector}.
First, recall from Eq.~\eqref{eq:combo} that the reverse SDE decomposes into a flow component and a diffusion component. Informally, running the reverse SDE for time $\tau$ amounts to running the probability flow ODE for time $(1 - \eta)\,\tau$, followed by a weak extra observation with relative precision $e^{2\eta\tau} - 1$. We will thus decompose the simulation into two stages:
\begin{itemize}
    \item \textbf{Predictor} (this section): approximate the probability flow ODE over $[s,s+h]$ by a piecewise polynomial curve $Z^{\rm P}$, using only a polylogarithmic number of score queries
    \item \textbf{Corrector} (Section~\ref{sec:corrector}): use $Z^{\rm P}$ to build a Gaussian process that approximates the reverse SDE, and then correct it with (a sophisticated form of) rejection sampling
\end{itemize}
Both stages will use the posterior mean at the start, which we query once and store as $\hat{\mathsf M} \triangleq \hat{\mathsf m}_s(x)$. We will refer to $\hat{\mathsf M}$ as the \emph{anchor}.

In Section~\ref{sec:extrapolation}, we describe our piecewise polynomial extrapolation procedure for obtaining $Z^{\rm P}$. In Section~\ref{sec:predictor_error}, we give a set of conditions under which the extrapolation succeeds. In Section~\ref{sec:regularity}, we show that these conditions hold as long as the posterior covariance at the \emph{beginning} of the time window is under control, a condition which we show how to certify in Section~\ref{sec:selector}.

\subsection{Piecewise polynomial extrapolation}
\label{sec:extrapolation}

The first step is to construct a piecewise polynomial approximation to the solution to the probability flow ODE from $s$ to $s + h$. We will denote the resulting approximation by $Z^{\rm P}: [s,s+h]\to \mathbb{R}^d$, where $Z^{\rm P}(s) = x$.

We will decompose the approximation into the Euler approximation plus a correction:
\begin{equation}
    Z^{\rm P}(s + \tau) = x + (e^\tau - 1)\,\hat{\mathsf M} + \Delta^{\rm P}(\tau)\,.
\end{equation}
The first two terms approximate the \emph{Euler line} $Z^{\rm E}(s + \tau) \triangleq x + (e^\tau - 1)\,\mathsf m_s(x)$, that is, the solution to the probability flow ODE given by freezing the posterior distribution at the start of the window. To construct the correction $\Delta^{\rm P}$, we will construct its derivative and integrate, writing
\begin{equation}
    \Delta^{\rm P}(\tau) \triangleq \int^\tau_0 v^{\rm P}(u)\,\mathrm{d}u\,.
\end{equation}
Because we want $\dot{Z}^{\rm P}(s+\tau)$ to be as close to the velocity $\mathsf m_{s+\tau}$ of the flow as possible, our goal is to ensure
\begin{equation}
    v^{\rm P}(\tau) \approx \mathsf m_{s+\tau}(Z^{\rm P}(s+\tau)) - e^\tau \hat{\mathsf M}\,.
\end{equation}

We will achieve this by progressively extrapolating $\dot{\Delta}^{\rm P}$ across longer and longer sub-intervals. We will divide up the interval $[0, h]$ into \emph{blocks} 
\begin{equation}
    [0,h] = [0,t_*) \sqcup [t_*, 2t_*)\sqcup [2t_*, 4t_*) \sqcup \cdots \sqcup [h/2, h]\,, \qquad \text{for} \qquad t_* \triangleq h/2^J\,,
\end{equation}
where $J$ is a logarithmic parameter to be tuned later. Further subdivide each block $[2^{b-1}t_*, 2^bt_*]$ into $k$ equal sub-intervals, for $k$ to be tuned later, each of length 
\begin{equation}
    \varsigma_b \triangleq 2^{b-1}t_*/k\,,
\end{equation}
and the first block $[0,t_*)$ into $k$ sub-intervals of length $\varsigma_0 \triangleq t_*/k$.
We refer to these as \emph{cells}.
The times that we use to extrapolate will be given by the endpoints of these cells, which we call the set of \emph{nodes} $\mathcal T_{\rm nodes}$.

The piecewise polynomial extrapolation proceeds as follows:
\begin{boxedalg}{Piecewise polynomial extrapolation}\label{alg:pred}
\begin{enumerate}
    \item Define $a_h \triangleq \eta h/C_a$, $b_h \triangleq \sqrt{1 + a_h}$, and the \emph{degree parameter} $r = \Theta(\sqrt{k})$. Choose $C_a\ge\eta k$ as in Appendix~\ref{app:const}, so that $\log b_h\le h/(2k)$ and every query time is at most $s+h$.
    \item Set $v^{\rm P} \equiv 0$ over the first block $[0,t_*)$.
    \item For every subsequent cell $[t, t+\varsigma)$:
        \begin{enumerate}
            \item \textbf{Compute $Z^{\rm P}$ at left node}: $v^{\rm P}$ has already been constructed over $[0,t)$, so compute $Z^{\rm P}(s + t)$ by integrating.
            \item \textbf{Estimate $v^{\rm P}$ at left node}:
            \begin{itemize}
                \item Sample $\omega\sim\mathsf{N}(0,I)$.
                \item Query the score oracle to get
                \begin{equation}
                    \hat{\mathsf m}^{\rm P}(t)\triangleq b_h^{-1} \hat{\mathsf m}_{s + t + \log b_h}(y) \quad \text{for} \quad y = \frac{1}{b_h}\,(Z^{\rm P}(s + t) + a_h e^t \hat{\mathsf M} + \sqrt{a_h}\omega)\,. \label{eq:mhatP}
                \end{equation}
                \item Set $v^{\rm P}(t) \triangleq \hat{\mathsf m}^{\rm P}(t) - e^t \hat{\mathsf M}$.
            \end{itemize}
            \item \textbf{Extrapolate to the full cell using past nodes}: over $[t,t+\varsigma)$ (including $h$ in the final cell), define $v^{\rm P}$ to be the unique polynomial of degree at most $r$ that agrees with previously constructed parts of $v^{\rm P}$ on the $r + 1$ nodes
            \begin{equation}
                t, t - \varsigma, t - 4\varsigma, t - 9\varsigma, \ldots, t - r^2\varsigma\,. \label{eq:quadratic}
            \end{equation}
        \end{enumerate}
    \item Compute $Z^{\rm P}$ across the entire window $[s,s+h]$ by integrating $v^{\rm P}$.
\end{enumerate}
\end{boxedalg}

\begin{figure}[htbp]
\centering
\begin{tikzpicture}[x=1.45cm,y=1cm]
  \draw[->] (0,0) -- (8.4,0) node[right] {\small $\tau$};
  \foreach \a/\w in {0/0.125,1/0.125,2/0.25,4/0.5} {
    \foreach \i in {0,...,8} \draw[black!50] (\a+\i*\w,-0.07) -- (\a+\i*\w,0.07);
  }
  \foreach \x/\lab in {0/0,1/{t_*},2/{2t_*},4/{4t_*},8/{8t_*=h}} {
    \draw (\x,-0.18) -- (\x,0.18); \node[below] at (\x,-0.22) {\small $\lab$};
  }
  \fill[gray!20] (0,0.02) rectangle (1,2.9);
  \draw[red!75!black,line width=1.8pt] (0,0) -- (1,0);
  \node[align=center] at (0.5,2.45) {\scriptsize $v^{\rm P}\!=0$\\[-1pt]\scriptsize (Euler line)};
  \draw[black!55,thick] (0.000,0.000) -- (0.050,0.000) -- (0.100,0.000) -- (0.150,0.000) -- (0.200,0.000) -- (0.250,0.000) -- (0.300,0.000) -- (0.350,0.001) -- (0.400,0.002) -- (0.450,0.003) -- (0.500,0.005) -- (0.550,0.008) -- (0.600,0.012) -- (0.650,0.018) -- (0.700,0.026) -- (0.750,0.036) -- (0.800,0.049) -- (0.850,0.064) -- (0.900,0.082) -- (0.950,0.103) -- (1.000,0.128) -- (1.050,0.156) -- (1.100,0.187) -- (1.150,0.222) -- (1.200,0.260) -- (1.250,0.302) -- (1.300,0.347) -- (1.350,0.396) -- (1.400,0.447) -- (1.450,0.502) -- (1.500,0.559) -- (1.550,0.618) -- (1.600,0.679) -- (1.650,0.741) -- (1.700,0.805) -- (1.750,0.868) -- (1.800,0.932) -- (1.850,0.995) -- (1.900,1.056) -- (1.950,1.115) -- (2.000,1.172) -- (2.050,1.225) -- (2.100,1.275) -- (2.150,1.320) -- (2.200,1.360) -- (2.250,1.396) -- (2.300,1.425) -- (2.350,1.449) -- (2.400,1.468) -- (2.450,1.481) -- (2.500,1.488) -- (2.550,1.490) -- (2.600,1.486) -- (2.650,1.478) -- (2.700,1.466) -- (2.750,1.450) -- (2.800,1.430) -- (2.850,1.407) -- (2.900,1.382) -- (2.950,1.354) -- (3.000,1.325) -- (3.050,1.294) -- (3.100,1.262) -- (3.150,1.229) -- (3.200,1.196) -- (3.250,1.162) -- (3.300,1.128) -- (3.350,1.094) -- (3.400,1.061) -- (3.450,1.027) -- (3.500,0.994) -- (3.550,0.962) -- (3.600,0.929) -- (3.650,0.898) -- (3.700,0.867) -- (3.750,0.837) -- (3.800,0.807) -- (3.850,0.778) -- (3.900,0.750) -- (3.950,0.723) -- (4.000,0.696) -- (4.050,0.670) -- (4.100,0.645) -- (4.150,0.621) -- (4.200,0.597) -- (4.250,0.574) -- (4.300,0.552) -- (4.350,0.531) -- (4.400,0.510) -- (4.450,0.491) -- (4.500,0.472) -- (4.550,0.453) -- (4.600,0.436) -- (4.650,0.419) -- (4.700,0.403) -- (4.750,0.388) -- (4.800,0.373) -- (4.850,0.359) -- (4.900,0.346) -- (4.950,0.333) -- (5.000,0.321) -- (5.050,0.310) -- (5.100,0.300) -- (5.150,0.290) -- (5.200,0.280) -- (5.250,0.272) -- (5.300,0.264) -- (5.350,0.256) -- (5.400,0.250) -- (5.450,0.243) -- (5.500,0.238) -- (5.550,0.233) -- (5.600,0.228) -- (5.650,0.224) -- (5.700,0.220) -- (5.750,0.218) -- (5.800,0.215) -- (5.850,0.213) -- (5.900,0.212) -- (5.950,0.211) -- (6.000,0.210) -- (6.050,0.210) -- (6.100,0.210) -- (6.150,0.211) -- (6.200,0.212) -- (6.250,0.214) -- (6.300,0.216) -- (6.350,0.219) -- (6.400,0.221) -- (6.450,0.225) -- (6.500,0.228) -- (6.550,0.232) -- (6.600,0.236) -- (6.650,0.241) -- (6.700,0.246) -- (6.750,0.251) -- (6.800,0.257) -- (6.850,0.262) -- (6.900,0.268) -- (6.950,0.275) -- (7.000,0.282) -- (7.050,0.289) -- (7.100,0.296) -- (7.150,0.303) -- (7.200,0.311) -- (7.250,0.319) -- (7.300,0.327) -- (7.350,0.335) -- (7.400,0.344) -- (7.450,0.353) -- (7.500,0.362) -- (7.550,0.371) -- (7.600,0.380) -- (7.650,0.390) -- (7.700,0.400) -- (7.750,0.410) -- (7.800,0.420) -- (7.850,0.430) -- (7.900,0.440) -- (7.950,0.451) -- (8.000,0.461);
  \node[black!65,anchor=west] at (3.4,1.75) {\small target: relative velocity of the flow};
  \draw[blue!70!black,densely dotted] (5.0,0) -- (5.0,0.321);
  \fill[blue!70!black] (5.0,0.321) circle (2.2pt);
  \draw[blue!70!black,densely dotted] (6.5,0) -- (6.5,0.228);
  \fill[blue!70!black] (6.5,0.228) circle (2.2pt);
  \draw[blue!70!black,densely dotted] (7.0,0) -- (7.0,0.282);
  \fill[blue!70!black] (7.0,0.282) circle (2.2pt);
  \draw[red!75!black,line width=1.8pt] (7.000,0.282) -- (7.025,0.285) -- (7.050,0.289) -- (7.075,0.293) -- (7.100,0.297) -- (7.125,0.302) -- (7.150,0.306) -- (7.175,0.310) -- (7.200,0.315) -- (7.225,0.319) -- (7.250,0.324) -- (7.275,0.329) -- (7.300,0.334) -- (7.325,0.339) -- (7.350,0.344) -- (7.375,0.350) -- (7.400,0.355) -- (7.425,0.360) -- (7.450,0.366) -- (7.475,0.372) -- (7.500,0.377);
  \node[blue!70!black,below] at (7.05,-0.22) {\small $t$};
  \node[blue!70!black,below] at (6.4,-0.22) {\small $t\!-\!\varsigma_3$};
  \node[blue!70!black,below] at (5.0,-0.22) {\small $t\!-\!4\varsigma_3$};
  \node[red!75!black,above,align=center] at (7.45,0.63) {\small $v^{\rm P}$ on\\[-1pt]\small the cell};
\end{tikzpicture}
\caption{Illustration of the predictor extrapolating the relative velocity over the cell $[t, t+\varsigma)$ within block $[4t_*, 8t_*)$ using the nodes $t, t - \varsigma, t - 4\varsigma$. In the first block $[0,t_*)$, the predictor approximates the relative velocity by zero.}\label{fig:predictor}
\end{figure}
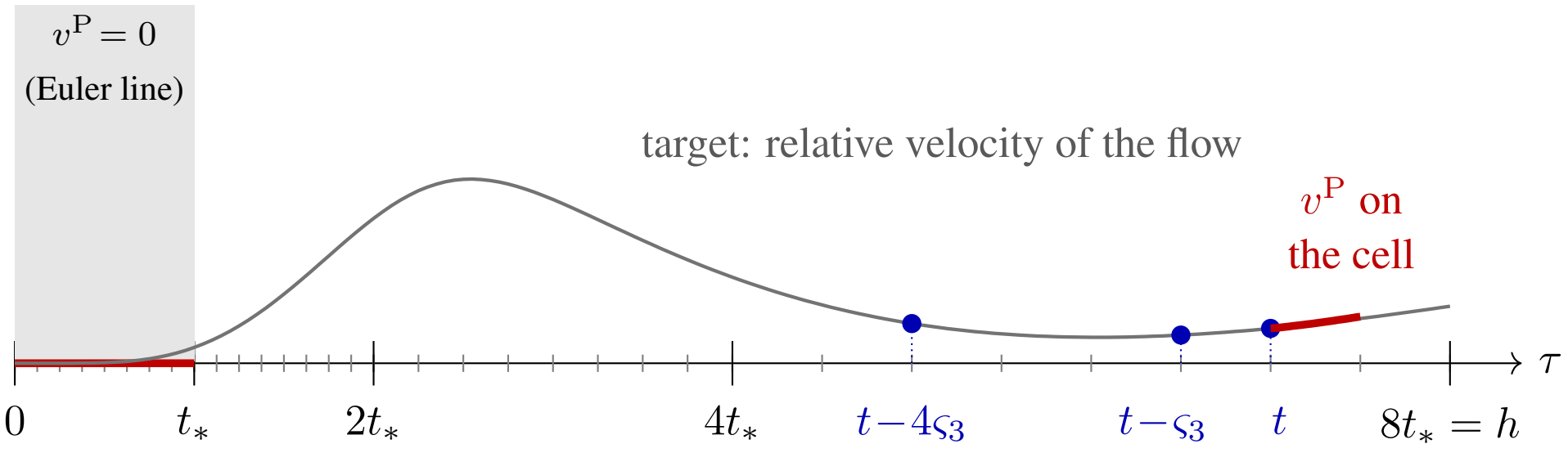

This is illustrated in Figure~\ref{fig:predictor}. Below, we justify the three main design decisions.

\paragraph{Definition of $\hat{\mathsf m}^{\rm P}(t)$.} In the absence of score estimation error, we can in fact take $\hat{\mathsf m}^{\rm P}(t) = \mathsf m_{s+t}(Z^{\rm P}(s+t))$ in Step 3(b) above. However, because we can only ensure that the score estimate is accurate on average, we need to incorporate a random perturbation.

The intuition for the definition of $y$ in Eq.~\eqref{eq:mhatP} is that the random perturbation should be induced by slightly advancing along the reverse diffusion via a weak extra observation (in the sense of Section~\ref{sec:advance_observe}), with relative precision $a_h$ and proxy $e^t\hat{\mathsf M}$. This advances the time parameter from $s + t$ to $s + t + \log b_h$, and the resulting denoiser $\hat{\mathsf m}_{s + t + \log b_h}$ must be scaled down by $b_h$ to match the scale of $e^t \hat{\mathsf M}$, giving rise to $\hat{\mathsf m}^{\rm P}(t)$ in Eq.~\eqref{eq:mhatP}. In Section~\ref{sec:predictor_error}, we invoke Lemma~\ref{lem:posteriorshift} to argue that the shift in posterior mean incurred by this weak extra observation is small provided that the Frobenius norm of the posterior covariance at $Z^{\rm P}(s+t)$ is appropriately bounded.

\paragraph{Extrapolating from quadratically spaced nodes.} The nodes in Eq.~\eqref{eq:quadratic} are chosen to ensure that errors in predicting the velocity of the flow at previous times compound gracefully. To see this with a simple example in one dimension, compare the polynomial interpolating points $\{(t_i, y_i)\}^r_{i=0}$ to one interpolating $\{(t_i, y'_i)\}^r_{i=0}$, where $|y_i - y'_i| \le \delta$ for all $i$. If $\{\mathcal L_i\}_{i=0}^r$ are the Lagrange polynomials that take value $1$ at one of the $t_i$'s and $0$ at all others, namely
\begin{equation}
    \mathcal L_i(t) \triangleq \prod_{j:\, j\neq i} \frac{t - t_j}{t_i - t_j}\,,
\end{equation}
then the interpolating polynomials for $\{(t_i, y_i)\}_{i=0}^r$ and $\{(t_i, y'_i)\}_{i=0}^r$ differ at a point $t$ by at most 
\begin{equation}
    \delta \cdot \sum_{i=0}^r |\mathcal L_i(t)|\,.    
\end{equation}

The nodes are chosen such that $\sum_{i=0}^r |\mathcal L_i(t)|$ is bounded over the range of $t$ that we would like to extrapolate to.
Suppose we are trying to extrapolate to $t = 1$, and the nodes $t_i$ were instead \emph{evenly} spaced, e.g., $t_i = -i$. Then,
\begin{equation}
    |\mathcal L_i(1)| = \prod_{j:\, j\neq i} \frac{j+1}{|j - i|} = \binom{r+1}{i+1}\,,
\end{equation}
which can be exponentially large in $r$. If instead we took $t_i = -i^2$, then for any $t\in[0,1]$, a calculation shows that
\begin{equation}
    |\mathcal L_0(t)| = \prod^r_{j=1} \Bigl(1 + \frac{t}{j^2}\Bigr) \lesssim 1 \qquad \text{and} \qquad |\mathcal L_i(t)| \lesssim \mathcal L_0(t) \cdot \frac{1}{i^2}\,.
\end{equation}
So, with quadratically spaced nodes, the deviation between the extrapolated points is under control.

\paragraph{Growing block sizes.} The exponentially increasing block sizes ensure that for each block $[2^j t_*, 2^{j+1} t_*]$, the extrapolation nodes span at most $(r^2/k)\,2^j t_*$, a small fraction of the distance $2^j t_*$ from the start of the window when $k$ is a sufficiently large multiple of $r^2$. The reason for this is that, as we will show in Section~\ref{sec:regularity}, the velocity of the true flow at time $s + \tau$ relative to the Euler line starting at time $s$ is analytic over a neighborhood of times proportional to $\tau$. So, as long as we extrapolate this relative velocity from previous nodes within this neighborhood, which our choice of nodes and block sizes guarantees, we can argue (Section~\ref{sec:predictor_error}) that the error of $Z^{\rm P}$ in estimating the true flow is small.

\subsection{Regularity along the flow implies accurate prediction}
\label{sec:predictor_error}

\paragraph{Regularity.} Here we provide regularity conditions under which the velocity relative to the Euler line is locally well-approximated by a low-degree polynomial. 

Let $Z^\star(s + \cdot)$ denote the solution to the probability flow ODE starting from $x$ at time $s$. Analogous to $\Delta^{\rm P}$ and $v^{\rm P}$, define the displacement of $Z^\star$ from the Euler line $Z^{\rm E}$ and its velocity relative to the Euler line by
\begin{equation}
    \Delta^\star(\tau) \triangleq Z^\star(s + \tau) - Z^{\rm E}(s + \tau)\,, \qquad v^\star(\tau) \triangleq \dot{\Delta}^\star(\tau) = \mathsf m_{s + \tau}(Z^\star(s + \tau)) - e^\tau \mathsf m_s(x)\,.
\end{equation}

Piecewise polynomial extrapolation succeeds only if the true velocity changes slowly over the window $[s, s+h]$. Recall from Section~\ref{sec:advance_observe} that the posterior mean is perturbed by an amount proportional to the Frobenius norm of the posterior covariance with each extra weak observation, so it is natural to insist that the overall step size $h$ times this norm is small. We thus define
\begin{equation}
    L_h \triangleq \frac{4\sigma}{h} \label{eq:Lhdef}
\end{equation}
and will argue that as long as the posterior covariance's Frobenius norm is bounded relative to this, then extrapolation accurately estimates the flow over times in $[s,s+h]$. More precisely, we will consider the following regularity condition.

\begin{definition}\label{def:regular}
    Let $C_{\rm reg} > 0$ be an absolute constant to be specified later (see Lemma~\ref{lem:regularity}). We say that $x$ is \emph{regular for time $s$ and step size $h$} if it is good (Definition~\ref{def:good}) and, for $0 < \tau \le h$, the following hold:
    \begin{itemize}
        \item \textbf{Covariance bound along the true flow}: $\|\Sigma_{s+\tau}(Z^\star(s + \tau))\|_{\rm F} \le C_{\rm reg} L_h$
        \item \textbf{First-order control}: $\|\dot{v}^\star(\tau)\| \le C_{\rm reg} \sqrt{L_h} \, (\ell D + 1/h)$
        \item \textbf{Higher-order control}: for all integers $k\ge 0$, $\|\partial^{(k)} v^\star(\tau)\| \le \sqrt{L_h}\, k!\, (C_{\rm reg}/\tau)^k$
    \end{itemize}
    Let $\mathcal{Z}_{\rm reg}$ denote the set of regular points for time $s$ and step size $h$.
\end{definition}

\noindent In addition to control of the covariance, regularity requires control of the time derivatives of the true relative velocity $v^\star$. Control of its first derivative will only be needed to control the error in approximating $v^\star$ by $0$ in the first block, and as long as $t_* \le h\,(\eta/C)^C$ for a sufficiently large constant $C$, this error is negligible. Control of the higher-order derivatives is the essential ingredient: It ensures that $v^\star$ is analytic over a neighborhood around $\tau$ of radius $\tau / C_{\rm reg}$, ensuring that it is well-approximated by a low-degree polynomial over that neighborhood, and moreover, the nodes used for extrapolation lie within this neighborhood.

What quality of approximation will we need downstream? As we will see in Section~\ref{sec:corrector}, a drift error bounded by $\epsilon'$ gives a KL error of at most $h(\epsilon')^2/(4\eta)$ over the window $[s,s+h]$, by Girsanov's theorem. In order for this KL error to be vanishing, we have to take $\epsilon' \ll \sqrt{\eta/h}$. This motivates defining the \emph{drift tolerance} parameter
\begin{equation}
    \epsilon_h \triangleq \sqrt{\eta L_h}\,,\label{eq:epsh}
\end{equation}
so that if the drift error is at most $\epsilon_h$, then the KL error is at most $\sigma$, by our choice of $L_h$.

\paragraph{Bounding predictor error.} Assuming regularity, we will be able to bound the distance between $Z^{\rm P}$ and $Z^\star$ across the entire step $[s,s+h]$. Along the way, we also establish that the predictor accurately estimates the velocity along $Z^{\rm P}$, as quantified by the error
\begin{equation}
    \Delta_{\rm vel}(t) \triangleq 
    v(t) - v^{\rm P}(t)\,, \qquad \text{for} \qquad v(t) \triangleq 
    \mathsf m_{s+t}(Z^{\rm P}(s+t)) - e^t \hat{\mathsf M}\,.
\end{equation}
Formally, we have the following:
\begin{lemma}\label{lem:predictor_guarantee}
    The following holds for a sufficiently small absolute constant $c > 0$. Assume:
    \begin{itemize}
        \item \textbf{Regularity}: $x$ is regular for time $s$ and step size $h$;
        \item \textbf{Accurate anchor}: $\|\hat{\mathsf M} - \mathsf m_s(x)\| \le c\epsilon_h$;
        \item \textbf{Accurate velocity at nodes}\footnote{Note that in the case of exact score, this condition holds automatically because we do not need to perturb with a weak extra observation and can simply take $\hat{\mathsf m}^{\rm P}(t) = \mathsf m_{s+t}(Z^{\rm P}(s+t))$.}: For all nodes $t\in \mathcal T_{\rm nodes}\cap [t_*,h)$, we have $\|v^{\rm P}(t) - v(t)\|\le 2c\epsilon_h$.
    \end{itemize} 
    Under these assumptions, take $r\deq\lceil C_r\log(e/\eta)\rceil$, $J\deq\lceil C_J\log(e/\eta)\rceil$, and $k\deq\lceil C_mr^2\rceil$ with the constants of Appendix~\ref{app:const}. Then, for all $0 \le t \le h$,
    \begin{equation}
        \|Z^{\rm P}(s+t) - Z^\star(s+t)\| \le \frac{1}{2}\,h\epsilon_h\,, \qquad \|\Delta_{\rm vel}(t)\| \le \epsilon_h\,, \qquad \|v(t)\|\le 3\sqrt{L_h}\,.
    \end{equation}
\end{lemma}

\begin{proof}[Proof sketch]
    The bulk of the intuition is contained in the unperturbed exact-score case, where $v^{\rm P} = v$ at the queried nodes and it suffices to show that $v^{\rm P}$ approximates $v^\star$. By the discussion around Definition~\ref{def:regular}, $v^\star$ is locally well-approximated by a low-degree polynomial, and by the discussion about the quadratic spacing of the nodes, any low-degree approximation error propagates gracefully. Because of the $\sqrt{L_h}$ prefactor in the third part of Definition~\ref{def:regular}, it thus suffices to take the degree $r$ of the approximation to be $r = \Theta(\log(e\sqrt{L_h}/\epsilon_h))=\Theta(\log(e/\eta))$ to achieve approximation error $\epsilon_h / 100$. The only catch is that $v^{\rm P}$ is extrapolated from the score evaluated at previous points along $Z^{\rm P}$ instead of along $Z^\star$. Inductively, the two curves at earlier nodes are within $h\epsilon_h$ of each other. The covariance bound in this neighborhood of $Z^\star$ (Appendix~\ref{app:near}) bounds the resulting velocity error by $O(L_h h\epsilon_h)$. Altogether, this ensures that $\|v^{\rm P} - v^\star\| \le \epsilon_h / 100 + O(hL_h\epsilon_h) \ll \epsilon_h$, as desired. Finally, the bound on $\|v(t)\|$ follows immediately from the bound on $v^\star$ with $k=0$ and the preceding approximation estimates.

In the case of approximate scores, we need to verify that $\|v^{\rm P}(t) - v(t)\| \le 2c\epsilon_h$ at the nodes. The discrepancy between $v^{\rm P}$ and $v$ comes from two sources: (1) score estimation error, and (2) the perturbation induced by the weak extra observation in the definition of $\hat{\mathsf m}^{\rm P}(t)$. Fortunately, we can show that for $x\sim q_s$, the probability that $x$ is regular, yet results in large discrepancy between $v^{\rm P}$ and $v$, can be bounded in terms of the score error and an exponentially small remainder. See Appendix~\ref{app:nodesproof} for the argument using Lemma~\ref{lem:posteriorshift}.
\end{proof}

\paragraph{Query complexity for the predictor.} Finally, we record the observation that the total number of queries that the predictor makes to the score oracle is \emph{polylogarithmic} in $1/\eta$. In Lemma~\ref{lem:predictor_guarantee}, we ultimately take $r = \Theta(\log(e/\eta)) = O(\ell)$, and the total number of cells in a given block is $k = \Theta(r^2) = O(\ell^2)$. There are $J+1$ blocks, with $J=\Theta(\log(e/\eta))$ and $t_*=h/2^J$. Because the first block requires no queries and each of the remaining $J$ blocks requires $k$ queries, the total number of queries made by the predictor is $O(\ell^3)$.

\subsection{Posterior covariance control at the outset implies regularity}
\label{sec:regularity}

Regularity is a condition on the whole flow and is cumbersome to check with a finite number of score oracle queries. Remarkably, however, we can show that regularity follows from a bound on the Frobenius norm of the posterior covariance at the start of the step. Formally, given an absolute constant $C_{\rm start} \ge 1$ to be tuned, define the set of initial points with bounded posterior covariance:
\begin{equation}
    \mathcal{Z}_{\rm start} \triangleq \{x\in\R^d \ : \ \|\Sigma_s(x)\|_{\rm F} \le C_{\rm start} L_h\}\,.
\end{equation}

The key result is that points in $\mathcal{Z}_{\rm start}$ are regular with overwhelming probability:

\begin{lemma}\label{lem:regularity}
    There is an absolute constant $C_{\rm reg}$ such that for every time $s$ and step size $h$ satisfying Eq.~\eqref{eq:admissible},
    \begin{equation}
        q_s(\mathcal{Z}_{\rm start} \backslash \mathcal{Z}_{\rm reg}) \lesssim e^{-\Theta(\ell)}\,.
    \end{equation}
\end{lemma}

\noindent This is the most technically involved part of our argument, and we defer the proof to Appendix~\ref{app:complex}.

The upshot is that in order to certify that the initial point $x$ has the regularity for time $s$ and step size $h$ needed for the predictor step to achieve the desired error bounds in Lemma~\ref{lem:predictor_guarantee}, it suffices to certify that the posterior covariance at $x$ is small enough. We show how to test this in Section~\ref{sec:covariance_estimate}.

\section{Corrector}
\label{sec:corrector}

With the predictor $Z^{\rm P}$ in hand, we now return to simulating the reverse SDE. As discussed at the beginning of Section~\ref{sec:predictor}, running the reverse SDE for time $\tau$ is informally the same as running the flow for time $(1 - \eta)\,\tau$ and then performing a weak extra observation. As we discuss in Section~\ref{sec:reference}, by replacing the true flow with the predictor and the unknown signal in the extra observation with a proxy given by the anchor $\hat{\mathsf M} = \hat{\mathsf m}_s(x)$, we obtain a Gaussian \emph{reference process} that we can simulate without further queries to the score oracle. We will show in Section~\ref{sec:drift_diff} that the difference between the drift of this reference process and the drift of the true process is bounded with high probability. In Section~\ref{sec:parametrix_corrector}, we then show how to use the \emph{parametrix method}, a sophisticated form of rejection sampling, to correct this bounded drift difference and obtain an accurate simulation of the reverse SDE over $[s,s+h]$.

\subsection{Deriving the reference process}
\label{sec:reference}

Given $\tau\in[0,h]$, define the intermediate time
\begin{equation}
    \tau^\circ \triangleq (1 - \eta)\,\tau\,.
\end{equation}
Using the predictor $Z^{\rm P}$, we will compute a Gaussian \emph{reference process} $(\widetilde{Z}_{s + \tau})_{\tau\in[0,h]}$ whose drift is close to that of the continuous-time process $(Z_{s+\tau})_{\tau\in[0,h]}$.

The continuous-time process $(Z_{s+\tau})_{\tau \in [0,h]}$ given in Eq.~\eqref{eq:combo} over this time window can informally be regarded as mixing flow from time $s$ to time $s + \tau^\circ$, and then diffusion from time $s + \tau^\circ$ to time $s + \tau$. By Section~\ref{sec:advance_observe}, the latter is equivalent to conditioning on an additional weak observation $\lambda X_0 + \sqrt{\lambda}\omega$ of the latent clean sample $X_0$, where $\omega\sim\mathsf{N}(0,I)$ and
\begin{equation}
    \lambda = e^{2(s + \tau)} - e^{2(s + \tau^\circ)}\,.
\end{equation}
In the notation of Section~\ref{sec:advance_observe}, we take
\begin{equation}
    u = s + \tau^\circ\,,\qquad u' = s + \tau\,, \qquad \text{so that} \qquad a = e^{2\eta\tau} - 1 \quad \text{and} \quad b = e^{\eta\tau}\,.
\end{equation}
The update rule in Eq.~\eqref{eq:EM} needs an iterate $y$ playing the role of $Z_u$, and a proxy $\beta$ for $e^uX_0$:

\begin{itemize}
    \item For $y$, we use the predictor's approximation $Z^{\rm P}(s + \tau^\circ)$ of the flow.
    \item For $\beta$, we use the Euler estimate $e^{(1-\eta)\tau}\hat{\mathsf M}$.
\end{itemize}

Substituting these choices into Eq.~\eqref{eq:EM}, we take the law of the resulting $y'$ to be the law of the reference process at time $s+\tau$:
\begin{equation}
    \widetilde{Z}_{s + \tau} \laweq \frac{y + a\beta + \sqrt{a}\omega}{b} = e^{-\eta \tau}\,Z^{\rm P}(s + \tau^\circ) + (e^\tau - e^{(1 - 2\eta)\tau})\,\hat{\mathsf M} + \sqrt{1 - e^{-2\eta\tau}}\,\omega\,. \label{eq:reference}
\end{equation}

Importantly, once the anchor $\hat{\mathsf M}$ and the curve $Z^{\rm P}$ have been computed, one can sample $\widetilde{Z}_{s + \tau}$ for any $\tau\in[0,h]$ without additional score queries. In fact, with anchor $\hat{\mathsf M}$ and predictor $Z^{\rm P}$ frozen, we realize $\widetilde{Z}$ as an Ornstein--Uhlenbeck process, whose drift we can compute explicitly. Defining
\begin{equation}
    \gamma(\tau) \triangleq e^{-\eta \tau}\,Z^{\rm P}(s + \tau^\circ) + (e^\tau - e^{(1 - 2\eta)\tau})\,\hat{\mathsf M} \label{eq:gbar}
\end{equation}
so that $\gamma(0) = x$, we set
\begin{equation}
    \widetilde{Z}_{s + \tau}\triangleq\gamma(\tau)+\sqrt{2\eta}\int_0^\tau e^{-\eta(\tau-v)}\,\mathrm{d}B_v\sim\mathsf{N}(\gamma(\tau),\, (1 - e^{-2\eta\tau})\, I)\,,
\end{equation}
which has the law \eqref{eq:reference} at every fixed $\tau$ and solves
\begin{equation}
    \mathrm{d}\widetilde{Z}_{s + \tau} = (F(\tau) - \eta\widetilde{Z}_{s + \tau})\,\mathrm{d}\tau + \sqrt{2\eta}\,\mathrm{d}B_\tau\,, \qquad \text{for} \qquad F \triangleq \dot{\gamma} + \eta\gamma\,.
\end{equation}
More explicitly, we can compute
\begin{equation}
    F(\tau) = (1 + \eta)\,e^\tau \hat{\mathsf M} + (1 - \eta)\,e^{-\eta\tau}\, (\dot{Z}^{\rm P}(s + \tau^\circ) - e^{(1 - \eta)\tau}\hat{\mathsf M})\,. \label{eq:Fdef}
\end{equation}

\subsection{Difference between the true and reference drifts}
\label{sec:drift_diff}

In this section, we argue that the difference between the true drift and the drift of the reference process is bounded with high probability. Intuitively, the deviation comes from three sources:
\begin{enumerate}
    \item Error incurred by $Z^{\rm P}$ in predicting the flow, or more precisely, by $\dot{Z}^{\rm P}$ in predicting the flow's \emph{velocity}:
    \begin{equation}
        \Delta_{\rm vel} \triangleq \mathsf m_{s + \tau^\circ}(Z^{\rm P}(s + \tau^\circ)) - \dot{Z}^{\rm P}(s + \tau^\circ)\,.
    \end{equation}
    \item Disturbance to the posterior mean at $Z^{\rm P}(s + \tau^\circ)$ under a weak observation of precision $e^{2(s+\tau)} - e^{2(s + \tau^\circ)}$:
    \begin{equation}
        \Delta_{\rm post} \triangleq e^{-\eta\tau}\mathsf m_{s+\tau}(\widetilde{Z}_{s + \tau}) - \mathsf m_{s + \tau^\circ}(Z^{\rm P}(s + \tau^\circ))\,.
    \end{equation}
    \item Difference between the anchor $\hat{\mathsf M}$ and the true posterior mean at $Z^{\rm P}(s + \tau^\circ)$:
    \begin{equation}
        \Delta_{\rm mean} \triangleq \mathsf m_{s + \tau^\circ}(Z^{\rm P}(s + \tau^\circ)) - e^{(1 - \eta)\tau}\hat{\mathsf M}\,.
    \end{equation}
\end{enumerate}
Note that in the notation of Section~\ref{sec:predictor_error}, $\Delta_{\rm vel} = \Delta_{\rm vel}(\tau^\circ)$ and $\Delta_{\rm mean} = v(\tau^\circ)$, both of which are bounded provided that the predictor succeeds (Lemma~\ref{lem:predictor_guarantee}).

More precisely, the difference between the reference drift and the true drift, both evaluated along the reference process, is given by
\begin{align*}
    \MoveEqLeft|F(\tau) - (1 + \eta)\, \mathsf m_{s + \tau}(\widetilde{Z}_{s + \tau})| \\
    &= \bigl|(1 - \eta)\,e^{-\eta\tau}\Delta_{\rm vel} + (1 + \eta)\,e^{\eta\tau}\Delta_{\rm post} + \bigl[(1 + \eta)e^{\eta\tau} - (1 - \eta)e^{-\eta\tau}\bigr]\, \Delta_{\rm mean}\bigr| \\
    &\lesssim |\Delta_{\rm vel}| + |\Delta_{\rm post}| + \eta\, |\Delta_{\rm mean}|\,.
\end{align*}

The polynomial extrapolation guarantees of Section~\ref{sec:predictor_error} ensure that the first error term $|\Delta_{\rm vel}|$ is bounded by $\epsilon_h$.
For the second error term, under the hypotheses of Lemma~\ref{lem:drift} below, Lemma~\ref{lem:posteriorshift} with $p=\ell$ shows that the disturbance to the posterior under a weak observation of relative precision $e^{2\eta\tau} - 1 = O(\eta\tau)$ is controlled by 
\begin{equation}
    \|\Delta_{\rm post}\|_{L^\ell} \lesssim \sqrt{\eta h\ell}\,L_h = 2\sqrt{\sigma\ell}\,\epsilon_h \lesssim \epsilon_h\,,
\end{equation}
where the norm is over the reference process and we used the covariance bound along the predictor (Appendix~\ref{app:drift}) and $hL_h=4\sigma$.
Finally, for the third error term, note that $|\Delta_{\rm mean}|$ can be somewhat large, but it is suppressed by $\eta$ and, by Lemma~\ref{lem:predictor_guarantee}, is bounded by $O(\sqrt{L_h})$. Putting everything together, we obtain the following guarantee:

\begin{lemma}\label{lem:drift}
    Suppose that $x$ is regular for time $s$ and step size $h$, and suppose that the predictor $Z^{\rm P}: [s,s+h]\to\mathbb{R}^d$ satisfies the bounds in Lemma~\ref{lem:predictor_guarantee}. Then, the reference drift $F$ in Eq.~\eqref{eq:Fdef} satisfies
    \begin{equation}
        \|F(\tau) - (1 + \eta)\,\mathsf m_{s + \tau}(\widetilde{Z}_{s+\tau})\|_{L^\ell(\widetilde{q}_{s+\tau})} \lesssim \epsilon_h
    \end{equation}
    for almost every $0 < \tau \le h$, where $\widetilde{q}_u \triangleq \mathrm{law}(\widetilde{Z}_u)$.
\end{lemma}

\subsection{Parametrix corrector}
\label{sec:parametrix_corrector}

We have established that the true continuous-time process and the Gaussian reference process are driven by virtually the same SDE, modulo a drift difference
\begin{equation}
    g_\tau \triangleq (1 + \eta)\,\mathsf m_{s + \tau} - F(\tau)
\end{equation}
which is bounded with high probability. As alluded to previously in the discussion around our definition of $\epsilon_h$, a drift difference bounded by $\epsilon_h$ gives, by Girsanov's theorem, a KL error of at most $h\epsilon^2_h/(4\eta)=\sigma$ for simulating the reverse SDE over $[s, s+h]$. While this KL error is vanishing, it is too much to simply add this up over all steps of the sampler. Instead, we need a mechanism for contracting this error further, which we achieve using the \emph{parametrix method}.

At a high level, the idea is that Girsanov additionally ensures that the likelihood ratio between the true process and the reference process is close to $1$. If we can estimate it, we can correct the discrepancy between the processes using rejection sampling. To estimate the likelihood ratio, the parametrix method expands the law of the true process around the reference process using Duhamel's formula, and it can be shown that this series expansion converges exponentially quickly. Formally, we obtain the following result.

\begin{lemma}[Parametrix corrector]\label{lem:parametrix}
    Let $F: [0,h]\to \mathbb{R}^d$ be bounded and measurable, and let $(X_\tau)_{\tau \in [0,h]}$ and $(X^\star_\tau)_{\tau \in [0,h]}$ solve the SDEs
    \begin{align}
        \mathrm{d}X_\tau &= (F(\tau) - \eta X_\tau)\,\mathrm{d}\tau + \sqrt{2\eta}\,\mathrm{d}B_\tau\,, & X_0 &= x \\
        \mathrm{d}X^\star_\tau &= (F(\tau) - \eta X^\star_\tau + \widetilde{g}_\tau(X^\star_\tau))\,\mathrm{d}\tau + \sqrt{2\eta}\,\mathrm{d}B_\tau\,, \qquad & X^\star_0 &= x\,,
    \end{align}
    where the drift difference $\widetilde{g}_\tau$ is measurable with $\|\widetilde{g}_\tau\|\le R$. If
    \begin{equation}
        \frac{hR^2}{\eta} \le \frac{1}{128\,(n+1)}
    \end{equation}
    for an integer $n \ge 1$, then there is an algorithm that, given access to the process $(X_\tau)_{\tau \in [0,h]}$, makes $n$ queries to $\widetilde{g}$ and returns a sample within total variation $2^{-(n+1)}$ of the law of $X^\star_h$.
\end{lemma}

\begin{proof}[Proof sketch]
    As $(X_\tau)_{\tau \in [0,h]}$ is an Ornstein--Uhlenbeck process, the transition kernel $K_{\tau'\to \tau}(z,\cdot)$ is Gaussian. Denoting the density of $X^\star_\tau$ by $p_\tau$, we know by Duhamel's formula that
    \begin{equation}
        p_\tau(y) = K_{0\to \tau}(x,y) + \int^\tau_0 \int p_{\tau'}(z)\,\langle \widetilde{g}_{\tau'}(z), \nabla_z K_{\tau'\to \tau}(z,y)\rangle\,\mathrm{d}z\,\mathrm{d}\tau'\,.
    \end{equation}
    Recursively substituting the formula into itself on the right-hand side allows us to express $p_h$ as a sum over $i\ge 0$ of terms given by integrations over times $\tau_i < \tau_{i-1} < \cdots < \tau_1 < h$:
    \begin{align}
        p_h(y) = K_{0\to h}(x,y) &+ \int_{0 < \tau_1<h}\int K_{0\to\tau_1}(x,z_1)\,\bigl\langle \widetilde{g}_{\tau_1}(z_1),\nabla_{z_1}K_{\tau_1\to h}(z_1,y)\bigr\rangle\,\mathrm{d}z_1\,\mathrm{d}\tau_1 \\
        &+ \int_{0<\tau_2<\tau_1<h}\iint K_{0\to\tau_2}(x,z_2)\,\bigl\langle \widetilde{g}_{\tau_2}(z_2),\nabla_{z_2}K_{\tau_2\to\tau_1}(z_2,z_1)\bigr\rangle \\
        &\hspace{7em}\cdot\bigl\langle \widetilde{g}_{\tau_1}(z_1),\nabla_{z_1}K_{\tau_1\to h}(z_1,y)\bigr\rangle\,\mathrm{d}z_2\,\mathrm{d}z_1\,\mathrm{d}\tau_2\,\mathrm{d}\tau_1 + \cdots
    \end{align}
    Dividing by $K_{0\to h}(x,y)$, we can rewrite this as
    \begin{align}
        \frac{p_h(y)}{K_{0\to h}(x,y)} = 1 &+ \int_{0 < \tau_1<h}\mathbb{E}\bigl[\bigl\langle\widetilde g_{\tau_1}(X_{\tau_1}),\nabla_1\log K_{\tau_1\to h}(X_{\tau_1},y)\bigr\rangle\bigm| X_h=y\bigr]\,\mathrm{d}\tau_1 \\
        &+ \int_{0<\tau_2<\tau_1<h}\mathbb{E}\bigl[\bigl\langle\widetilde g_{\tau_2}(X_{\tau_2}),\nabla_1\log K_{\tau_2\to\tau_1}(X_{\tau_2},X_{\tau_1})\bigr\rangle \\
        &\hspace{7em}\cdot\bigl\langle\widetilde g_{\tau_1}(X_{\tau_1}),\nabla_1\log K_{\tau_1\to h}(X_{\tau_1},y)\bigr\rangle\bigm| X_h=y\bigr]\,\mathrm{d}\tau_2\,\mathrm{d}\tau_1 + \cdots
    \end{align}
    In other words, the $i$-th summand in the Duhamel expansion of the likelihood ratio follows the reference process and introduces a ``kick'' $\langle \widetilde{g}, \nabla \log K\rangle$ at each of the times $\tau_i < \cdots < \tau_1$. Because $\|\widetilde{g}\|\le R$, provided that $R$ is sufficiently small, the $L^1$ norm of the integrated term decays exponentially in $i$, and we can thus truncate the Duhamel expansion after $n$ steps and incur an $L^1$ error of $2^{-(n+1)}$.
    
    It remains to turn the truncated expansion into a sample. For this, we first simulate a trajectory under the reference process at randomly chosen times $\tau_n < \cdots < \tau_1 < h$, and then form a Monte Carlo estimate of the truncated expansion of the likelihood ratio by evaluating the integrands therein at these times. One subtlety is that the distribution over times must be chosen so that the variance of this Monte Carlo estimator is controlled. Recalling that the $\langle \widetilde{g}_{\tau'}, \nabla \log K_{\tau'\to\tau}\rangle$ terms scale inversely in $\sqrt{\tau - \tau'}$, we will choose the density for the times to cancel this. With this likelihood ratio estimate, call it $W_n$, in hand, we can simply perform rejection sampling by accepting the endpoint of the current trajectory of the reference process with probability $\mathrm{clip}_{[0,1]}(W_n - 1/2)$, and otherwise outputting an independent sample of the reference process at time $h$.
\end{proof}

\noindent One small caveat is that the above result requires that the drift difference be \emph{uniformly} bounded, whereas in reality we only know that it is bounded with high probability. We therefore clip the drift difference computed with the approximate score. For $R\deq\Cclip\epsilon_h$, we use
\begin{equation*}
  \widetilde g_\tau(y)\deq\Pi_R\bigl((1+\eta)\,\hat{\mathsf m}_{s+\tau}(y)-F(\tau)\bigr)\,.
\end{equation*}
Appendix~\ref{app:clipping} bounds the clipping error and accounts separately for the score error.

\paragraph{Query complexity for the corrector.} Once $Z^{\rm P}$ has been formed by the predictor, no further score queries are needed to form the reference process. The parametrix corrector makes $n\deq\lceil 2\ell\rceil$ score queries, one per evaluation of $\widetilde g$, giving error at most $2^{-(n+1)}$ in Lemma~\ref{lem:parametrix}.

\section{Adaptively choosing the step size}
\label{sec:selector}

The last two sections have established---provided that the Frobenius norm $\norm{\Sigma_s(x)}_{\rm F}$ of the posterior covariance at the beginning of a predictor--corrector step is bounded by $L_h$---that we can accurately simulate the SDE for a duration of length $h$. Equivalently, we can run the predictor--corrector step for a total step size $h \lesssim \sigma / \norm{\Sigma_s(x)}_{\rm F}$. In this section, we show how to estimate this quantity with a small number of score queries, in order to adaptively select the step size $h$.

In Section~\ref{sec:permitted}, we define the grid of step sizes that one can choose from at a given time step of the sampler. In Section~\ref{sec:covariance_estimate}, we show how to estimate $\norm{\Sigma_s(x)}_{\rm F}$ using score queries, in order to inform the choice of step size. In Section~\ref{sec:sampler}, we provide the full specification of our sampling algorithm, by combining this step size selection with the ingredients from the preceding sections.

\subsection{Permitted steps}
\label{sec:permitted}

We use step sizes $2^j h_{\rm f}$ for $0\le j\le J_{\rm grid}$. We choose the \emph{fine step size} $h_{\rm f}$ and the \emph{coarse step size} $h_{\rm c}$ by setting
\begin{equation*}
  h_{\rm f}\deq \frac{T}{\lceil TD/\sigma\rceil}\,,\qquad J_{\rm grid}\deq \left\lfloor\log_2\frac{\sigma}{Nh_{\rm f}}\right\rfloor\,,\qquad h_{\rm c}\deq 2^{J_{\rm grid}}h_{\rm f}\,.
\end{equation*}
Then, $T$ is an integer multiple of $h_{\rm f}$, and $h_{\rm f}=\Theta(\sigma/D)$ and $h_{\rm c}=\Theta(\sigma/N)$ satisfy Eq.~\eqref{eq:admissible}, as do the intermediate step sizes. The sampler only visits the \emph{grid times} $(u_{\min} + h_{\rm f} \mathbb Z) \cap [u_{\min}, u_{\max})$ before reaching $u_{\max}$.

At a typical $x\sim q_s$, it is always safe to take a fine step of size $h_{\rm f}$, as
\begin{equation}
    \norm{\Sigma_s(x)}_{\rm F} \le \tr \Sigma_s(x) \lesssim D \lesssim L_{h_{\rm f}}\,,
\end{equation}
though we must take more aggressive steps when possible in order to achieve sublinear query complexity.

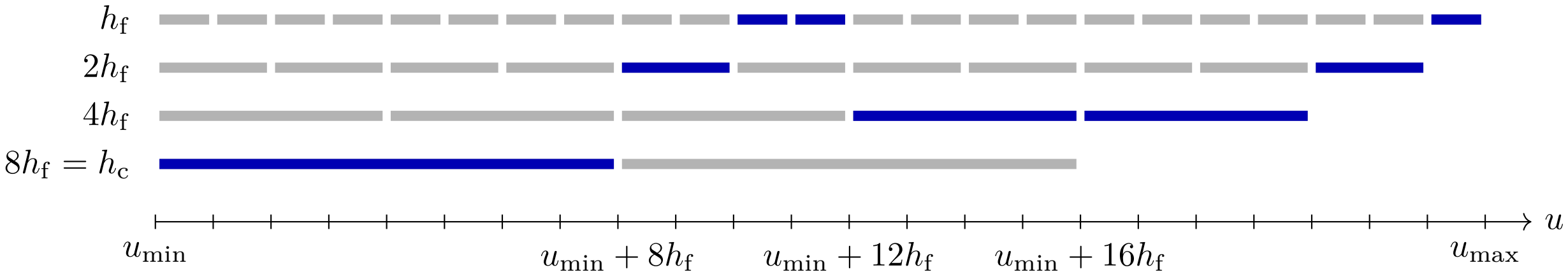
\begin{figure}[h!]
\centering
\begin{tikzpicture}[x=0.6cm,y=0.5cm]
  \foreach \j/\len/\lab in {0/1/{h_{\rm f}},1/2/{2h_{\rm f}},2/4/{4h_{\rm f}},3/8/{8h_{\rm f}=h_{\rm c}}} {
    \pgfmathsetmacro{\yy}{-\j}
    \node[left] at (-0.2,\yy) {\small $\lab$};
    \pgfmathtruncatemacro{\n}{floor(23/\len)-1}
    \foreach \i in {0,...,\n} {
      \draw[gray!60,line width=3pt] (\i*\len+0.07,\yy) -- (\i*\len+\len-0.07,\yy);
    }
  }
  \foreach \a/\b/\j in {0/8/3,8/10/1,10/11/0,11/12/0,12/16/2,16/20/2,20/22/1,22/23/0} {
    \draw[blue!70!black,line width=3pt] (\a+0.07,-\j) -- (\b-0.07,-\j);
  }
  \draw[->] (0,-4.2) -- (23.8,-4.2) node[right] {\small $u$};
  \foreach \x in {0,...,23} \draw (\x,-4.05) -- (\x,-4.35);
  \node[below] at (0,-4.35) {\small $u_{\min}$};
  \foreach \x in {8,12,16} \node[below] at (\x,-4.35) {\small $u_{\min}+\x h_{\rm f}$};
  \node[below] at (23,-4.35) {\small $u_{\max}$};
\end{tikzpicture}
\caption{Permitted steps on 23 fine intervals of length $h_{\rm f}$, and one possible run (blue), with shorter steps where the covariance is large. Here, $u_{\max} - u_{\min}$ is not perfectly divisible by the coarse length $h_{\rm c}$, so smaller steps are needed near the end.}\label{fig:grid}
\end{figure}

Finally, we impose an additional constraint: at a grid time $s$, we only allow steps of size $2^j h_{\rm f}$ such that $2^j h_{\rm f}$ divides $s-u_{\min}$ and $s+2^j h_{\rm f}\le u_{\max}$; see Figure~\ref{fig:grid} for an illustration. We refer to these as the \emph{permitted} step sizes at time $s$. We write $h^{\max}_s$ for the longest step size permitted at time $s$.

\subsection{Covariance estimator}
\label{sec:covariance_estimate}

By design, $h_{\rm f}$ is always a permitted step size. If it is the only permitted size, then we simply set $h = h_{\rm f}$. But if it is legal to take more aggressive steps, we want to pick the most aggressive choice possible while respecting the constraint $\|\Sigma_s(x)\|_{\rm F} \le L_h$. To do this, we need to estimate $\|\Sigma_s(x)\|_{\rm F}$.

To do so, one might attempt to use the fact that $\Sigma_s = D\mathsf m_s$, by second-order Tweedie's identity, and perform finite differencing to directly estimate $\Sigma_s$ from score queries. Unfortunately, producing an estimate of the full covariance matrix would require a number of queries which grows with the dimension, and furthermore, the mere assumption that the score estimation errors are bounded does not immediately ensure accuracy of finite differencing.

Instead, we will use the fact from Section~\ref{sec:advance_observe} that a weak extra observation of $x$ with relative precision $a$ and noise $\omega$ shifts the posterior mean by approximately $\sqrt{a}\,\Sigma_s(x)\,\omega$, and the length of the random vector $\Sigma_s(x)\,\omega$ is close to $\norm{\Sigma_s(x)}_{\rm F}$ in expectation.

This suggests the following natural estimator. Fix a relative precision $a_{\rm sel}$ and define $b_{\rm sel} \triangleq \sqrt{1 + a_{\rm sel}}$. For a batch size $n_{\rm sel}$, compute the posterior mean shifts and covariance norm estimate
\begin{equation}
    \zeta_i \triangleq b^{-1}_{\rm sel}\hat{\mathsf m}_{s + \log b_{\rm sel}}\Bigl(\frac{x + a_{\rm sel}\hat{\mathsf M} + \sqrt{a_{\rm sel}}\omega_i}{b_{\rm sel}}\Bigr) - \hat{\mathsf M}\,, \qquad \omega_1,\ldots,\omega_{n_{\rm sel}}\sim \mathsf{N}(0,I)\,, \label{eq:zetas}
\end{equation}
\begin{equation}
    \hat{\Phi}_s \triangleq \Bigl(\frac{1}{a_{\rm sel} n_{\rm sel}} \sum^{n_{\rm sel}}_{i=1} \|\zeta_i\|^2\Bigr)^{1/2}\,.    \label{eq:Zdef}
\end{equation}
To set $a_{\rm sel}$, first note that we cannot take $a_{\rm sel}$ too small, as division by $\sqrt{a_{\rm sel}}$ amplifies score errors present in $\hat{\mathsf m}_s(x)$. On the other hand, under the hypotheses of Lemma~\ref{lem:posteriorshift} with $p=\ell$, the exact posterior mean shift satisfies $\|\mu_{\asel}(\omega_i)/\sqrt{\asel}-\Sigma_s(x)\,\omega_i\|_{L^\ell}\lesssim \ell\sqrt{\asel D}\,(1\vee\|\Sigma_s(x)\|_{\rm F})$. We thus take 
\begin{equation}
    a_{\rm sel} \triangleq \sigma/(\ell D)
\end{equation}
to make the coefficient $\ell\sqrt{\asel D}=\sqrt{\sigma\ell}$ small. We bound the score errors in $\zeta_i$ separately. Finally, because $\norm{\Sigma_s(x)\,\omega}^2$ has subexponential tails, by taking $n_{\rm sel} = \Theta(\ell)$ we can safely union bound over all rounds of step size selection and ensure that $\hat{\Phi}_s$ is an accurate estimate for $\norm{\Sigma_s(x)}_{\rm F}$. This bound is formalized in the following lemma, the proof of which is routine and deferred to Appendix~\ref{app:covariance_test}.

\begin{lemma}\label{lem:sel}
    Let $s$ be a time with $h^{\max}_s > h_{\rm f}$, and let $x \sim q_s$. Given the $\zeta_i$'s defined in Eq.~\eqref{eq:zetas}, form the covariance norm estimate $\hat{\Phi}_s$ in Eq.~\eqref{eq:Zdef}.
    With probability at least $1 - O(e^{-\Theta(\ell)} + h^{\max}_s \epsilon^2_{\rm sc} \ell^4/\eta)$, the estimate $\hat{\Phi}_s$ satisfies
    \begin{equation}
        \frac{3}{4}\,\|\Sigma_s(x)\|_{\rm F} - \frac{1}{32}\,L_{h^{\max}_s} \le \hat{\Phi}_s \le \frac{5}{4}\,\|\Sigma_s(x)\|_{\rm F} + \frac{1}{32}\,L_{h^{\max}_s}\,. \label{eq:selbd}
    \end{equation}
\end{lemma}

\noindent We thus have a procedure for step size selection: estimate the posterior covariance norm using $\hat{\Phi}_s$, and take the largest \emph{permitted} step size $h$ for which $\hat{\Phi}_s \le L_h / 4$, and otherwise take $h = h_{\rm f}$ if no such choice exists.

\subsection{Sampling algorithm}
\label{sec:sampler}

We are finally ready to specify our sampling algorithm.

\begin{boxedalg}{Optimal diffusion sampler}\label{alg:sampler}
\begin{enumerate}
    \item \textbf{Initialize}: Set $x\sim \mathsf{N}(0,I)$ and $s \triangleq u_{\min}$.
    \item While $s < u_{\max}$ and fewer than $\Kcap$ steps have been taken (the cap $\Kcap$ is fixed in Eq.~\eqref{eq:Kcap}):
    \begin{enumerate}
        \item \textbf{Compute anchor}: Query $\hat{\mathsf M} \triangleq \hat{\mathsf m}_s(x)$.
        \item \textbf{Select step size} (Section~\ref{sec:covariance_estimate}): If $h^{\max}_s=h_{\rm f}$, take $h=h_{\rm f}$ without estimating the covariance. Otherwise, form the covariance norm estimate $\hat{\Phi}_s$ (Eqs.~\eqref{eq:zetas} and~\eqref{eq:Zdef}) and take the largest permitted step size $h$ for which $\hat{\Phi}_s \le L_h / 4$. If no such step exists, take $h=h_{\rm f}$.
        \item \textbf{Predict} (Section~\ref{sec:predictor}): Compute $Z^{\rm P}$ over $[s,s+h]$ using piecewise polynomial extrapolation (Algorithm~\ref{alg:pred}).
        \item \textbf{Correct} (Section~\ref{sec:corrector}): Form the reference process $(\widetilde{Z}_{s+\tau})_{\tau\in[0,h]}$ (Eq.~\eqref{eq:reference}) and run the parametrix corrector with the clipped perturbation $\widetilde g$ of Section~\ref{sec:parametrix_corrector} to get a new endpoint at time $s+h$.
        \item \textbf{Advance}: Replace $x$ with this endpoint, and replace $s$ with $s + h$.
    \end{enumerate}
    \item If $s = u_{\max}$, output $e^{-u_{\max}}x$; otherwise output $0$.
\end{enumerate}
\end{boxedalg}

Recall from previous sections that the query complexities of the predictor step and of the corrector step are both $\mathrm{poly}(\ell)$, so every iteration of Step 2 makes at most that many queries to the score oracle. To bound the number of steps, we study an uncapped comparison process that starts from $q_{\umin}$, uses the same selection rule, and follows the exact reverse SDE. Outside events of small probability and failures of the covariance estimates, it takes $\widetilde O(N)$ steps. The cap $\Kcap=\widetilde O(N)$ in Step 2 makes this bound deterministic (Appendix~\ref{app:score}).

\section{Bounding the query complexity}
\label{sec:count}

Here, we finally see the payoff of the previous sections. Thus far, we have shown that the step size schedule, and thus the query complexity, of our sampler is entirely dictated by the Frobenius norm of the posterior covariance at the beginning of every step. Specifically, the step size should scale inversely with this norm. If we can show that this norm is not too large too often, then we can achieve favorable query complexity.

\subsection{Warm-up: squared Frobenius norm in expectation} 
\label{sec:expected_frob}

As a starting point, we first give a standard calculation showing that the posterior covariance is small \emph{in expectation} along the true reverse SDE $(Z_u)_{\umin \le u \le \umax}$. By the second-order version of the I-MMSE relation, we can relate the rate of change in the \emph{expected trace} of the posterior covariance to the expected squared Frobenius norm. Defining $I_u\triangleq I(X_0;Y_u + G)$, where $G \sim \mathsf N(0,I)$, ${\tr_u} \triangleq \mathbb{E} \tr \Sigma_u(Z_u)$, and $\Phi_u \triangleq \|\Sigma_u(Z_u)\|_{\rm F}$, we have
\begin{equation}
    \partial_u I_u={\tr_u}\,, \qquad \partial_u {\tr_u} = 2\,{\tr_u} - 2\,\E \Phi^2_u\,,
\end{equation}
and integrating this over the range of times traversed by the sampler, we get
\begin{equation}
    \int^{u_{\max}}_{u_{\min}} \mathbb{E} \Phi^2_u\,\mathrm{d}u = \int^{u_{\max}}_{u_{\min}} {\tr_u}\,\mathrm{d}u - \frac{1}{2}\,{\tr_{u_{\max}}} + \frac{1}{2}\,{\tr_{u_{\min}}} \le I_{u_{\max}}\le O(\dstar\ell)\,.
\end{equation}
Here, we use $\partial_u (e^{-2u}{\tr_u})\leq 0$ and hence $I_u=\int_{-\infty}^u{\tr_v}\,\mathrm dv\ge\frac12\,{\tr_u}$, which gives $\frac12\,{\tr_{\umin}}\le I_{\umin}$. The inequality $I_{u_{\max}}\le O(\dstar\ell)$ follows from a standard covering argument with the Gaussian capacity bound; see~\cite[Chapter 12]{Chewi26Book}.

This establishes that \emph{in expectation} over $s\in[u_{\min}, u_{\max}]$ and $x\sim q_s$, we have $\|\Sigma_s(x)\|_{\rm F} \lesssim \sqrt{\dstar}$ up to logarithmic factors. In particular, by Jensen's inequality,
\begin{equation}
    \mathbb{E}\int^{u_{\max}}_{u_{\min}}\Phi_u\,\mathrm{d}u \lesssim \sqrt{\dstar}\,\ell\,. \label{eq:EO}
\end{equation}
In the next subsection, we formally relate this to the query complexity. In Appendix~\ref{app:occ}, we further show that $\int^{u_{\max}}_{u_{\min}}\Phi_u\,\mathrm d u$ does not deviate from $O(\sqrt{\dstar}\,\ell)$ too often, therefore proving the desired $\widetilde{O}(N)$ query complexity.

\subsection{Relating the number of steps to the average Frobenius norm over time}
\label{sec:L1}

Whereas the previous section bounds the \emph{expectation} of the (squared) Frobenius norm, the number of queries made along a trajectory of our sampler is a \emph{random} quantity that depends on the Frobenius norms of the actual posterior covariances realized along the way. 

The key insight is that the step size selector only shortens a step when the covariance is large. That is, if $h$ is the selected step size at time $s$ and the estimate $\hat{\Phi}_s$ satisfies Eq.~\eqref{eq:selbd}, then
\begin{equation}
    h < h^{\max}_s \quad \implies \quad \Phi_s \gtrsim L_h\,. \label{eq:shorten}
\end{equation}

How does this bound the number of steps?
Fix $h < h_{\rm c}$, and suppose that a step of size $h$ was taken in an interval $[s,s+2h]$, where $s+2h\le\umax$ and $s$ is a multiple of $2h$.\footnote{Technically, we should instead write ``$s-\umin$ is a multiple of $2h$'', but we do not do so to keep the notation light.}
Then, we claim that the sampler must have visited time $s$: since steps of size $h'$ are only permitted at times which are multiples of $h'$, then the sampler can only skip over time $s$ if it takes a step of size at least $4h$, but since $s$ and $s+2h$ are multiples of $2h$ and a step of size $4h$ lands at a multiple of $4h$, such a step would land at $s+2h$ or beyond, leaving no room for the step of size $h$.
Moreover, at time $s$, the selected step has length at most $h$, although $2h$ was permitted. On the event in Eq.~\eqref{eq:selbd}, Eq.~\eqref{eq:shorten} therefore gives $\Phi_s\gtrsim L_h$.

Let us temporarily assume that when $\Phi_s \gtrsim L_h$, then also $\Phi_u \gtrsim L_h$ for at least half of the times $u$ in the window $[s-h, s]$.
Under this assumption, we can count the number of steps of size $h$, since there are at most two steps of size $h$ in $[s,s+2h]$. Allowing also for the $O(1)$ boundary intervals at this scale gives
\begin{align*}
    \text{\# steps of size}~h \lesssim 1+ \frac{1}{h} \int_{\umin}^{\umax} \mathbf 1\{\Phi_u \gtrsim L_h\}\,\mathrm d u\,.
\end{align*}
Summing over the dyadic scale of step sizes $< h_{\rm c}$,
\begin{align*}
    [\text{\# steps of size} < h_{\rm c}]
    &\lesssim J_{\rm grid} + \int_{\umin}^{\umax} \sum_{h :\,\Phi_u \gtrsim L_h} \frac{1}{h}\,\mathrm d u
    \lesssim J_{\rm grid} + \int_{\umin}^{\umax} \frac{\Phi_u}{\sigma}\,\mathrm d u\,,
\end{align*}
since $\Phi_u \gtrsim L_h$ if and only if $h \gtrsim \sigma/\Phi_u$.
Moreover, there are at most $\lfloor T/h_{\rm c} \rfloor$ steps of size $h_{\rm c}$. The $O(J_{\rm grid})$ term above already accounts for the smaller steps needed near the endpoints.
Thus, the total number of steps is bounded by
\begin{align*}
    \text{\# steps}
    &\lesssim \Bigl\lfloor \frac{T}{h_{\rm c}} \Bigr\rfloor + J_{\rm grid} + \frac{1}{\sigma} \int_{\umin}^{\umax} \Phi_u\,\mathrm d u
    \le \widetilde O(N) + \frac{1}{\sigma} \int_{\umin}^{\umax} \Phi_u\,\mathrm d u\,.
\end{align*}
By Eq.~\eqref{eq:EO}, the integral has expectation $O(\sqrt{\dstar}\,\ell) = \widetilde{O}(\sqrt{\dstar})$, as desired.

\paragraph{Some loose ends.} The above argument assumed that
when the covariance at $s$ is large, it does not happen suddenly: for fixed times $r<u\le r+h$, it is unlikely that $\Phi_r \le L_h$ and yet $\Phi_u \gg L_h$. This is justified by the fact that if the starting point of $[r, r+h]$ is regular, the true reverse SDE is close to the Gaussian reference process, and under the latter, the posterior at $u\in[r,r+h]$ is the posterior at a point of the flow, whose covariance is controlled by regularity, tilted by a weak extra observation; Lemma~\ref{lem:posteriorshift} shows that the tilt does not substantially amplify the covariance (see Lemma~\ref{lem:twotimes} in Appendix~\ref{app:count} for details). Averaging over $r$ in the window $[s-h,s]$ shows that, outside an event of small probability, $\Phi_r$ is small on at most half of the window (see Lemma~\ref{lem:charge}).

By Cauchy--Schwarz and the integrated second-moment bound in Section~\ref{sec:expected_frob}, $\E[(\int_{\umin}^{\umax}\Phi_u\,\dd u)^2]\le T\int_{\umin}^{\umax}\E\Phi_u^2\,\dd u\lesssim\dstar\ell^2$. Markov's inequality applied to the square gives a query bound of $\widetilde O(N+\sqrt{\dstar/\epsilon})$ for a truncation error of $\epsilon$ in total variation. But in fact we can achieve polylogarithmic dependence on $\epsilon$ by establishing a subexponential tail bound for this integral (see Theorem~\ref{thm:occ} in Appendix~\ref{app:occ} for details).

\section{Query complexity lower bound}
\label{sec:overiew_lbd}

We now turn to the lower bound in Theorem~\ref{thm:lower}. Whereas for our upper bound we designed a sampler to simulate the reverse process, for our lower bound we allow arbitrary randomized adaptive sampling algorithms, including those that never simulate this process.

\cite{xun2026query} proved a lower bound of $\Omega\left(\sqrt{d/\log (d/\esc)}\right)$ by hiding the size of a random codebook and hence the location of its critical window of noise levels $t$. In Appendix~\ref{app:lower-window}, we slightly sharpen their result, establishing the $\Omega\left(\sqrt{d/\log (e/\esc)}\right)$ lower bound in Theorem~\ref{thm:lower}, yielding the first term in Theorem~\ref{thm:lower}. In this section, we instead give an overview for how to obtain the second term, namely a query lower bound of $d\eta$.

For the random codebook used to obtain the first term, we randomly choose one size at a time uniformly from a geometric sequence; here, we use an \emph{entire} geometric sequence at once. Even knowing the sizes and weights of the sub-codebook components, the sampler must find points $x$ where the score reveals information about the codewords.

We now state our accuracy-dependent query lower bound formally. A randomized algorithm $\mathcal A$ may query $\shat_t(x)$ adaptively at any $x\in \R^d$ and $t>0$, even $t<\delta$. Let $\tau$ be its query count in an algorithm run given access to the score oracle $\shat$ of target distribution $\pi$, where $\pi$ has second moment at most $d$ and $\shat$ is a fixed score estimate satisfying $t\,\E_{\pi_t}\|\shat_t-\mathsf s_t\|^2\le\esc^2$ for all $t>0$. Define the \emph{worst-case expected query complexity} $\mathcal Q(\mathcal A)\deq\sup_{\pi,\shat}\E_{\mathcal A}\tau$. In this section, we describe the proof of the following lower bound on $\mathcal{Q}(\mathcal{A})$ for any successful algorithm $\mathcal{A}$:

\begin{theorem}\label{thm:accuracy-dependent}
    Let $d\ge1$, $0<\delta\le1$, $0\le\esc\le1$ and $0<\eps\le1/10$. If $\mathcal A$ guarantees $\HH(\pi_\delta,\hat\pi)\le\eps$ for every such $\pi$ and score estimate $\shat$, then
    \begin{equation}
        \mathcal Q(\mathcal A)\gtrsim d\,\frac{\esc^2}{\eps^2}\,.
    \end{equation}
\end{theorem}

Taking $\eps=\esc/\sqrt\eta$ gives the $d\eta$ term in Theorem~\ref{thm:lower}. Notice that it suffices to take $\delta=1$, since adding independent noise $\normal(0,(1-\delta)I_d)$ to the output of a sampler for $\pi_\delta$ gives a sampler for $\pi_1$ with no greater Hellinger error. We consider $d$ large enough and $\eps>e^{-c_0d}$ with an absolute constant $c_0$ here. Appendix~\ref{app:lower-dense} gives the full proof.

\paragraph{Proof strategy.}
Our random \emph{codebook} $\mathcal C$ consists of points (\emph{codewords}) drawn independently from a known \emph{reference distribution} $\rho$. To ensure the second moment guarantee holds deterministically for the distributions in our lower bound family, we take $\rho\deq\gamma_d(\cdot\mid A)$, with $\gamma_d\deq\normal(0,I_d)$ and $A$ the origin-centered ball of radius $\sqrt{d}$. Write $\varphi_t$ for the density of $\normal(0,tI_d)$ and $\rho_t\deq\rho*\varphi_t$. 

We put probability mass $\beta$ on the codewords and $1-\beta$ on $\rho$. Averaging over $\mathcal C$ gives $\rho$ before $\normal(0,I_d)$ smoothing and $\rho_1$ after smoothing. Yet the sampler must be accurate for \emph{each} realization of the codebook. 

Whereas the argument of~\cite{xun2026query} lower bounded the number of queries needed to approximately discern the size of the codebook, in our argument the size can even be known to the sampler, and instead we lower bound the number of queries needed to identify the \emph{support} of the codebook. Our general strategy will be to adversarially construct an approximate score oracle which, for any \emph{fixed} query $(t,x)$, returns exactly $\mathsf s_t^\rho(x)$ with high probability over the randomness of $\mathcal C$.

\paragraph{The dense codebook.} A smaller $\beta$ makes the codewords easier to hide, since they contribute less to the score. However, it also makes them safer for the sampling algorithm to ignore: Sampling from $\rho_1$ gives TV error at most $\beta$ and hence Hellinger error at most $\sqrt{2\beta}$. Thus we need $\beta\gtrsim\eps^2$.

Recall from~\cite{chen2026parallelism} that for a uniform codebook of size $M$, individual codewords begin to stand out in the posterior in the critical window of $t$ with width $\widetilde\Theta(1/\sqrt{d})$. Conversely, for fixed $t=\Theta(1)$, the range of $\log M$ where $t$ lies in the critical window is of width $\widetilde\Theta(\sqrt{d})$. To avoid the critical window effect making sampling easier, we split the probability mass $\beta$ uniformly over many \emph{sub-codebooks} of size $M_i$, with successive $\log M_i$'s spaced by a constant. Within each sub-codebook, each codeword has the same weight. The critical windows of sub-codebooks thus overlap extensively; thus we also call $\mathcal C$ the \emph{dense codebook}.

\begin{construction}[The dense codebook]\label{con:dense-codebooks}
  Fix a small absolute constant $\kappa>0$ as in Lemma~\ref{lem:codeword-test} and let $J\deq\lfloor\kappa d/(4\log 2)\rfloor$. Draw all codewords $X_{ij}$ of $\mathcal C\deq(\mathcal C_1,\ldots,\mathcal C_J)$ independently from $\rho$, with $\mathcal C_i\deq(X_{ij})_{j=1}^{M_i}$ of size $M_i\deq 2^{J+i}$. For $0<\beta\le1/2$, give each sub-codebook probability mass $\beta/J$ and set
  \begin{equation}\label{eq:dense-codebook-measure}
      \rho_{\mathcal C_i}\deq\frac1{M_i}\sum_{j=1}^{M_i}\delta_{X_{ij}}\,,\qquad
      \pi_{\mathcal C}\deq(1-\beta)\rho+\frac{\beta}{J}\sum_{i=1}^J\rho_{\mathcal C_i}\,.
  \end{equation}
\end{construction}

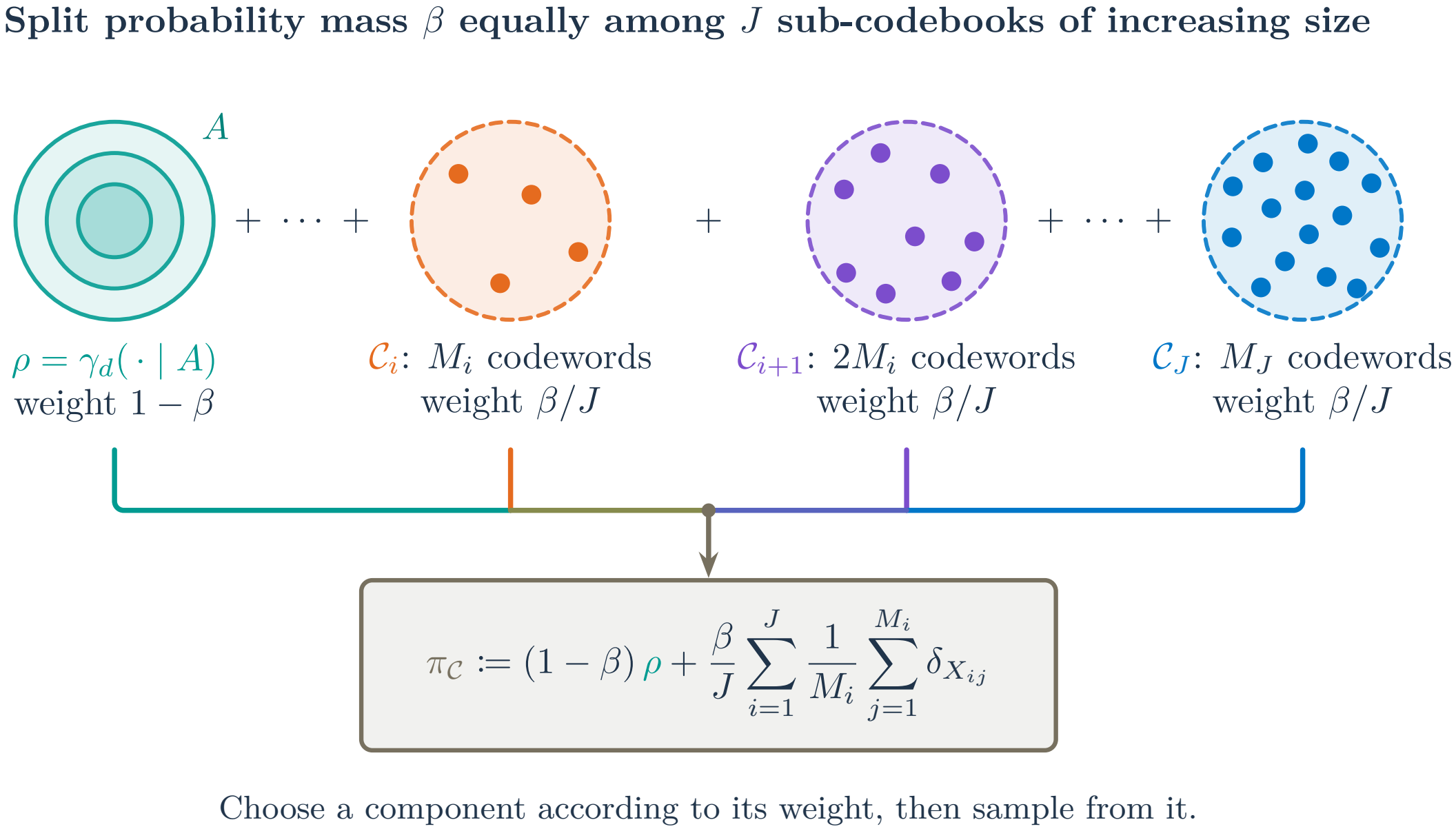
\begin{figure}[!htbp]
  \begingroup\renewcommand{\rmdefault}{lmr}\DeclareFontSeriesDefault[rm]{bf}{bx}\normalfont
  \tikzset{every picture/.append style={line cap=round,line join=round}}
  \centering
  \definecolor{FigLeftMix}{HTML}{868B4D} \definecolor{FigRightMix}{HTML}{5863BE} \definecolor{FigAllMix}{HTML}{77705F}
  \begin{tikzpicture}[font=\small,
    arr/.style={-{Stealth[length=2.5mm,width=1.85mm]},draw=FigAllMix,line width=1.4pt,line cap=round,line join=round},
    branch/.style={line width=1.4pt,line cap=round,line join=round,rounded corners=2.5pt},
    dot/.style={circle,inner sep=1.9pt},
    every node/.style={text=FigInk}]
    \node[anchor=west,font=\small\bfseries] at (0,2.7)
    {Split probability mass $\beta$ equally among $J$ sub-codebooks of increasing size};
    \begin{scope}[xshift=1.2cm,yshift=0.8cm]
      \fill[FigTeal!10] (0,0) circle (0.95);
      \fill[FigTeal!20] (0,0) circle (0.65);
      \fill[FigTeal!35] (0,0) circle (0.35);
      \foreach \rr in {0.35,0.65,0.95}{\draw[FigTeal!90,line width=1.1pt] (0,0) circle (\rr);}
      \node[anchor=south west,text=FigTeal!85!black] at (.70,.65) {$A$};
      \node[align=center] at (0,-1.55) {\textcolor{FigTeal}{$\rho=\gamma_d(\,\cdot\mid A)$}\\weight $1-\beta$};
    \end{scope}
    \begin{scope}[xshift=5.0cm,yshift=0.8cm]
      \filldraw[fill=FigOrange!12,draw=FigOrange!90,line width=1.1pt,dash pattern=on 3pt off 2pt] (0,0) circle (0.95);
      \foreach \x/\y in {-0.5/0.45,0.2/0.25,-0.1/-0.6,0.65/-0.3}{\node[dot,fill=FigOrange] at (\x,\y) {};}
      \node[align=center] at (0,-1.55) {\textcolor{FigOrange}{$\mathcal C_i$}: $M_i$ codewords\\weight $\beta/J$};
    \end{scope}
    \begin{scope}[xshift=8.8cm,yshift=0.8cm]
      \filldraw[fill=FigPurple!12,draw=FigPurple!90,line width=1.1pt,dash pattern=on 3pt off 2pt] (0,0) circle (0.95);
      \foreach \x/\y in {-0.6/0.3,-0.25/0.65,0.32/0.45,0.08/-0.15,0.65/-0.2,-0.58/-0.5,-0.2/-0.7,0.43/-0.58}{\node[dot,fill=FigPurple] at (\x,\y) {};}
      \node[align=center] at (0,-1.55) {\textcolor{FigPurple}{$\mathcal C_{i+1}$}: $2M_i$ codewords\\weight $\beta/J$};
    \end{scope}
    \begin{scope}[xshift=12.6cm,yshift=0.8cm]
      \filldraw[fill=FigBlue!12,draw=FigBlue!90,line width=1.1pt,dash pattern=on 3pt off 2pt] (0,0) circle (0.95);
      \foreach \x/\y in {-0.67/0.33,-0.38/0.56,0.05/0.74,0.35/0.57,0.66/0.36,-0.68/-0.16,-0.3/0.12,0.02/0.29,0.38/0.05,0.74/-0.26,-0.4/-0.64,-0.17/-0.39,0.23/-0.54,0.52/-0.65,0.06/-0.13}{\node[dot,fill=FigBlue] at (\x,\y) {};}
      \node[align=center] at (0,-1.55) {\textcolor{FigBlue}{$\mathcal C_J$}: $M_J$ codewords\\weight $\beta/J$};
    \end{scope}
    \node at (3.0,0.8) {$+\ \cdots\ +$};
    \node at (6.9,0.8) {$+$};
    \node at (10.7,0.8) {$+\ \cdots\ +$};
    \draw[branch,FigTeal] (1.2,-1.40)--(1.2,-1.98)--(5.0,-1.98);
    \draw[branch,FigOrange] (5.0,-1.40)--(5.0,-1.98);
    \draw[branch,FigPurple] (8.8,-1.40)--(8.8,-1.98);
    \draw[branch,FigBlue] (12.6,-1.40)--(12.6,-1.98)--(8.8,-1.98);
    \draw[branch,FigLeftMix] (5.0,-1.98)--(6.9,-1.98);
    \draw[branch,FigRightMix] (8.8,-1.98)--(6.9,-1.98);
    \fill[FigAllMix] (6.9,-1.98) circle (1.9pt);
    \node[anchor=north,align=center,draw=FigAllMix,line width=1.2pt,fill=FigAllMix!10,
    rounded corners=3pt,minimum width=189.62pt,minimum height=46.44pt,inner sep=4pt] (densemixture) at (6.9,-2.63)
    {$\displaystyle \textcolor{FigAllMix}{\pi_{\mathcal C}}\deq(1-\beta)\,\textcolor{FigTeal}{\rho}+
    \frac{\beta}{J}\sum_{i=1}^J\frac1{M_i}\sum_{j=1}^{M_i}\delta_{X_{ij}}$};
    \draw[arr] (6.9,-1.98)--(densemixture.north);
    \node[font=\footnotesize,anchor=north] at ([yshift=-8pt]densemixture.south)
    {Choose a component according to its weight, then sample from it.};
  \end{tikzpicture}
  \par\endgroup
  \caption{In Construction~\ref{con:dense-codebooks}, the colors distinguish sub-codebooks. All codewords are drawn independently from the same distribution $\rho$. Each sub-codebook has weight $\beta/J$, so doubling its size halves the probability mass per codeword.}
  \label{fig:dense-mixture}
\end{figure}

\paragraph{Recognizing a sample from the codebook.}
Given $x=X_{ij}+G$ with independent $G\sim\normal(0,I_d)$, we can estimate $X_{ij}$ by $x/2$, since $\E_G\|tx-X_{ij}\|^2=(1-t)^2\|X_{ij}\|^2+t^2d\le ((1-t)^2+t^2)\,d$ and this upper bound attains its minimum of $d/2$ at $t=1/2$. This suggests checking whether $x/2$ is close to \emph{some} codeword. Define
\begin{equation}
    \Gamma_{\mathcal C}\deq\Bigl\{x\in\R^d:\min_{i,j}\|x/2-X_{ij}\|^2\le3d/4\Bigr\}\,.
\end{equation}
By standard Gaussian concentration, $X_{ij}+G\in\Gamma_\mathcal C$ with high probability. For fixed $x$, the probability over the randomness of $\mathcal C$ that $x/2$ is close to a codeword is exponentially small, so this allows $e^{\kappa d}$ codewords and hence $J\asymp d$ sub-codebooks. Formally, write $\pi_{\mathcal C,t}\deq\pi_{\mathcal C}*\varphi_t$, and since $\sum_i M_i<2^{2J+1}\le e^{\kappa d}$, Lemma~\ref{lem:codeword-test} shows, for an absolute constant $c_{\rm hit}>0$,
\begin{equation}
    \inf_{\mathcal C}\pi_{\mathcal C,1}(\Gamma_{\mathcal C})\ge\beta/2\,,
    \qquad \sup_{x\in\R^d}\PP_{\mathcal C}\{x\in\Gamma_{\mathcal C}\}\le e^{-c_{\rm hit}d}\,.
\end{equation}
This gives a \emph{separation} on $\Gamma_\mathcal C$ between $\pi_{\mathcal C,1}$ and any law $Q$ independent of the codebook, since $\E_{\mathcal C} Q(\Gamma_{\mathcal C})\le e^{-c_{\rm hit}d}$. Hellinger distance bounds the difference of the square root of any event probability, so for $\eps\le\sqrt\beta/4$, an accurate sampler must land in $\Gamma_\mathcal C$ with probability at least $(\sqrt{\beta/2}-\eps)^2\gtrsim\beta$.

\paragraph{Hiding the probability mass.}
Recall that we aim to make $\shat_t(x)=\mathsf s_t^\rho(x)$ for any fixed $x$ with as much probability over $\mathcal C$ as possible. We start constructing the adversarial score oracle from the true score $\mathsf s_t^{\pi_\mathcal C}$. Tweedie's formula suggests omitting the contributions of codewords with small posterior probabilities. Omitting all the codewords leaves exactly the score $\mathsf s_t^\rho$ of the reference distribution. Fix $(t,x)$ and define
\begin{equation}
    W_t(y;x)\deq\frac{\varphi_t(x-y)}{\rho_t(x)}\,,\qquad
    w_{ij}(x)\deq\frac{W_t(X_{ij};x)}{M_i}\,.
\end{equation}
Here $W_t(y;x)$ is the likelihood ratio of observing $x$ given $X_0=y$ versus $X_0\sim\rho$. Since each $X_{ij}$ has prior probability mass $\beta/(JM_i)$, the posterior probabilities of the $\rho$ component and the individual codewords are proportional to $1-\beta$ and $(\beta/J)w_{ij}(x)$, respectively.

Here we again see the benefit of splitting $\beta$. The sampler must still land in $\Gamma_{\mathcal C}$ with probability $\Omega(\beta)$, yet the posterior probability of each codeword is at most $2(\beta/J)w_{ij}(x)$ since $\beta\le 1/2$.

In general, the \emph{contribution} of $X_{ij}$ to $\mathsf s_t^{\pi_{\mathcal C}}(x)-\mathsf s_t^\rho(x)$ is its posterior probability times $(X_{ij}-x)/t-\mathsf s_t^\rho(x)$. We aim to retain only contributions of codewords with $w_{ij}(x)>K$ for a cutoff $K\ge1$. Raising $K$ makes it easier to hide the codewords but may increase the score error.

\begin{construction}[The adversarial score oracle]\label{con:likelihood-cutoff-score}
    We keep a fraction $c_{ij}(x)\in[0,1]$ of the contribution for each codeword $X_{ij}$ and return the score
    \begin{equation}
        \shat_t(x)\deq\mathsf s_t^\rho(x)+\frac{\sum_{i,j}c_{ij}(x)\,\frac{\beta}{J}w_{ij}(x)\left(\frac{X_{ij}-x}{t}-\mathsf s_t^\rho(x)\right)}{1-\beta+\frac{\beta}{J}\sum_{i,j}w_{ij}(x)}\,.
    \end{equation}
    Initially, $c_{ij}(x)$ is zero for $w_{ij}(x)\le K$ and one for $w_{ij}(x)\ge2K$, with smooth interpolation in between. At each $t$, the score error of this initial estimate under $\pi_{\mathcal C,t}$ determines what fraction of each omitted contribution we restore. See Eq.~\eqref{eq:dense-retention} in Appendix~\ref{app:lower-dense} for the definition of $c_{ij}(x)$.
\end{construction}

We summarize the properties of the codebook and score oracle constructions below (Proposition~\ref{prop:accuracy-dependent-full}). For $2^{-J/4}\le\beta\le1/2$ and $K\ge1$, the following holds with absolute constants $C_{\rm sc},c_{\rm hit}>0$:
\begin{enumerate}
    \item \emph{Score accuracy.} For every $\mathcal C$ and $t>0$,
    \begin{equation}
        t\,\E_{\pi_{\mathcal C,t}}\|\shat_t-\mathsf s_t^{\pi_{\mathcal C}}\|^2\le C_{\rm sc}\frac{\beta^2K}{d}\,.
    \end{equation}
    \item \emph{Indistinguishability.} For every fixed query $(t,x)$,
    \begin{equation}
        \PP_{\mathcal C}\{\shat_t(x)\ne\mathsf s_t^\rho(x)\}\le\frac3K
    \end{equation}
    \item \emph{Separation.} The set $\Gamma_{\mathcal C}$ satisfies
    \begin{equation}
        \inf_{\mathcal C}\pi_{\mathcal C,1}(\Gamma_{\mathcal C})\ge\beta/2\,,
        \qquad \sup_{x\in\R^d}\PP_{\mathcal C}\{x\in\Gamma_{\mathcal C}\}\le e^{-c_{\rm hit}d}\,.
    \end{equation}
\end{enumerate}

\paragraph{Deducing the query lower bound.}
Suppose the sampler $\mathcal A$ satisfies the accuracy guarantee, $\eps\le\sqrt\beta/4$ and $C_{\rm sc}\beta^2K/d\le\esc^2$. Couple two runs of $\mathcal A$ using the same randomness $R$ of $\mathcal A$ independent of $\mathcal C$. One run uses the oracle $\shat$ from Construction~\ref{con:likelihood-cutoff-score} and outputs $\hat X$. The other uses the exact score $\mathsf s^\rho$ of $\rho$ and makes $\tau_\rho$ queries.

Fix $R$. Consider the first differing query answer, if any, of these $\tau_\rho$ queries on $\rho$. Since these queries are fixed conditioned on $R$, union bound gives probability at most $3\tau_\rho/K$ over $\mathcal C$. For $\hat X$ to lie in $\Gamma_{\mathcal C}$, either a query answer must differ or the output of the run on $\rho$ must lie in $\Gamma_\mathcal C$. Averaging over $\mathcal C$ and then $R$, we have
\begin{equation}
    (\sqrt{\beta/2}-\eps)^2\le\PP_{\mathcal C,R}\{\hat X\in\Gamma_{\mathcal C}\}
    \le e^{-c_{\rm hit}d}+\frac{3\E_R\tau_\rho}{K}
    \le e^{-c_{\rm hit}d}+\frac{3\mathcal Q(\mathcal A)}{K}
\end{equation}
Since $e^{-c_{\rm hit}d}\le\eps^2$ by our choice of $c_0$, we get $\mathcal Q(\mathcal A)\gtrsim\beta K$. Take $\beta\deq16\eps^2$, then $2^{-J/4}\le\beta\le1/2$ by our choice of $c_0$ and $\eps\le1/10$. Write
\begin{equation}
    K_*\deq\frac{d\esc^2}{C_{\rm sc}\beta^2}
\end{equation}
If $K_*\ge1$, take $K=K_*$ to ensure the score error guarantee and also get
\begin{equation}
    \mathcal Q(\mathcal A)\gtrsim\beta K\asymp\frac{d\esc^2}{\beta}\asymp\frac{d\esc^2}{\eps^2}
\end{equation}
If $K_*<1$, Lemma~\ref{lem:constant-query-bound} suffices since $d\esc^2/\eps^2\asymp\beta K_*<\beta\le1/2$. Summarizing both cases, we obtain the lower bound.

\begin{remark}
    Appendices~\ref{app:lower-data} and~\ref{app:oracle-lipschitz} extend the lower bounds to algorithms with preprocessing and to Lipschitz score oracles, respectively.
\end{remark}

\bibliographystyle{alpha}
\bibliography{diffusion}

\end{document}